\PassOptionsToPackage{table}{xcolor}
\documentclass[10pt,twocolumn,letterpaper]{article}
\usepackage[pagenumbers]{cvpr}
\usepackage{fancyhdr}
\usepackage[T1]{fontenc}
\definecolor{techblue}{RGB}{39,117,195}
\usepackage{multirow}
\usepackage{colortbl}
\usepackage{pifont}
\usepackage{fvextra}
\definecolor{LightBlue}{rgb}{0.68,0.85,0.9}
\newcommand{\cmark}{\ding{51}}
\newcommand{\xmark}{\ding{55}}

\newcommand{\methodabbr}{\textsc{BLIP-Live-MoD}\xspace}

\newcommand{\methodbackbone}{\textsc{ProMM}\xspace}

\newcommand{\benchfull}{Multimodal Proactive Benchmark}
\newcommand{\benchabbr}{\textsc{MM-ProBench}}

\usepackage{tikz}
\definecolor{titlecardblue}{HTML}{EEF7FB}
\definecolor{cvprblue}{rgb}{0.21,0.49,0.74}
\usepackage[pagebackref,breaklinks,colorlinks,allcolors=cvprblue]{hyperref}
\def\confName{CVPR}
\def\confYear{2027}
\title{\methodabbr{}: Learning to See Modalities on Demand\\for Proactive Streaming Video Understanding}
\newcommand{\paperauthor}[2]{\mbox{#1\textsuperscript{#2}}}
\author{%
  \paperauthor{Dominick Reilly}{1,2}\quad
  \paperauthor{Kanchana Ranasinghe}{1}\quad
  \paperauthor{Shelby Heinecke}{1}\quad
  \paperauthor{Silvio Savarese}{1}\\[3pt]
  \paperauthor{Ran Xu}{1}\quad
  \paperauthor{Juan Carlos Niebles}{1}\quad
  \paperauthor{Srijan Das}{2}\quad
  \paperauthor{Honglu Zhou}{1}}
\newcommand{\titleaffiliations}{%
  \textsuperscript{1}Salesforce AI Research\qquad
  \textsuperscript{2}University of North Carolina at Charlotte}
\makeatletter
\newcommand{\preprinttitlecard}{%
  \begin{tikzpicture}
    \node[fill=titlecardblue,rounded corners=11pt,outer sep=0pt,inner sep=15pt,
          text width=\dimexpr\textwidth-30pt\relax] {%
      {\raggedright\sffamily\bfseries\fontsize{16}{19}\selectfont\@title\par}
      \medskip
      {\raggedright\sffamily\small\bfseries\@author\par}
      \smallskip
      {\small\titleaffiliations\par}
      \medskip
      \begingroup
        \renewenvironment{abstract}{\small\setlength{\parindent}{0pt}}{\par}
        \begin{abstract}
Proactive video understanding models typically operate on fixed visual inputs, overlooking potentially useful information from modalities such as depth and gaze. However, continuously observing all available modalities incurs substantial sensing and computational costs, and can even degrade performance. We propose \textbf{\methodabbr{}}, which enables proactive models to dynamically select which modalities to observe throughout a video stream. \methodabbr{} uses learnable, proactive probes to extract information from intermediate visual encoder features and incorporates these representations into the streaming history. A proactive modality control mechanism jointly predicts whether to respond and which modalities to observe next. We further introduce a two-stage training strategy with Confidence-aware Modality Labeling, which derives modality-selection supervision from ground-truth answer likelihoods without requiring explicit selection annotations. We evaluate \methodabbr{} across five benchmarks spanning egocentric and exocentric viewpoints, and introduce \textbf{\benchfull{} (\benchabbr{})}, an egocentric benchmark of 1,002 human-verified gaze and depth-triggered proactive events. 
\methodabbr{} achieves 37.0 mean F1 on \benchabbr{}, outperforming always-on multimodal perception by 8.8\%, and 46.3 PAUC on ProactiveVideoQA-EGO, matching the performance of always-on multimodal perception while observing half as many frames per timestep and consuming an estimated 2.1$\times$ less power.
\end{abstract}
      \endgroup
      \smallskip
      {\small\sffamily\hypersetup{urlcolor=techblue}%
       \raisebox{-8pt}[0pt][0pt]{%
         \textbf{Project page:} \mbox{\href{https://bliplive.salesforceresearch.ai/blip-live-mod}{bliplive.salesforceresearch.ai/blip-live-mod}}}%
       \hfill\raisebox{\dimexpr\ht\strutbox-\height\relax}{\includegraphics[width=0.58in]{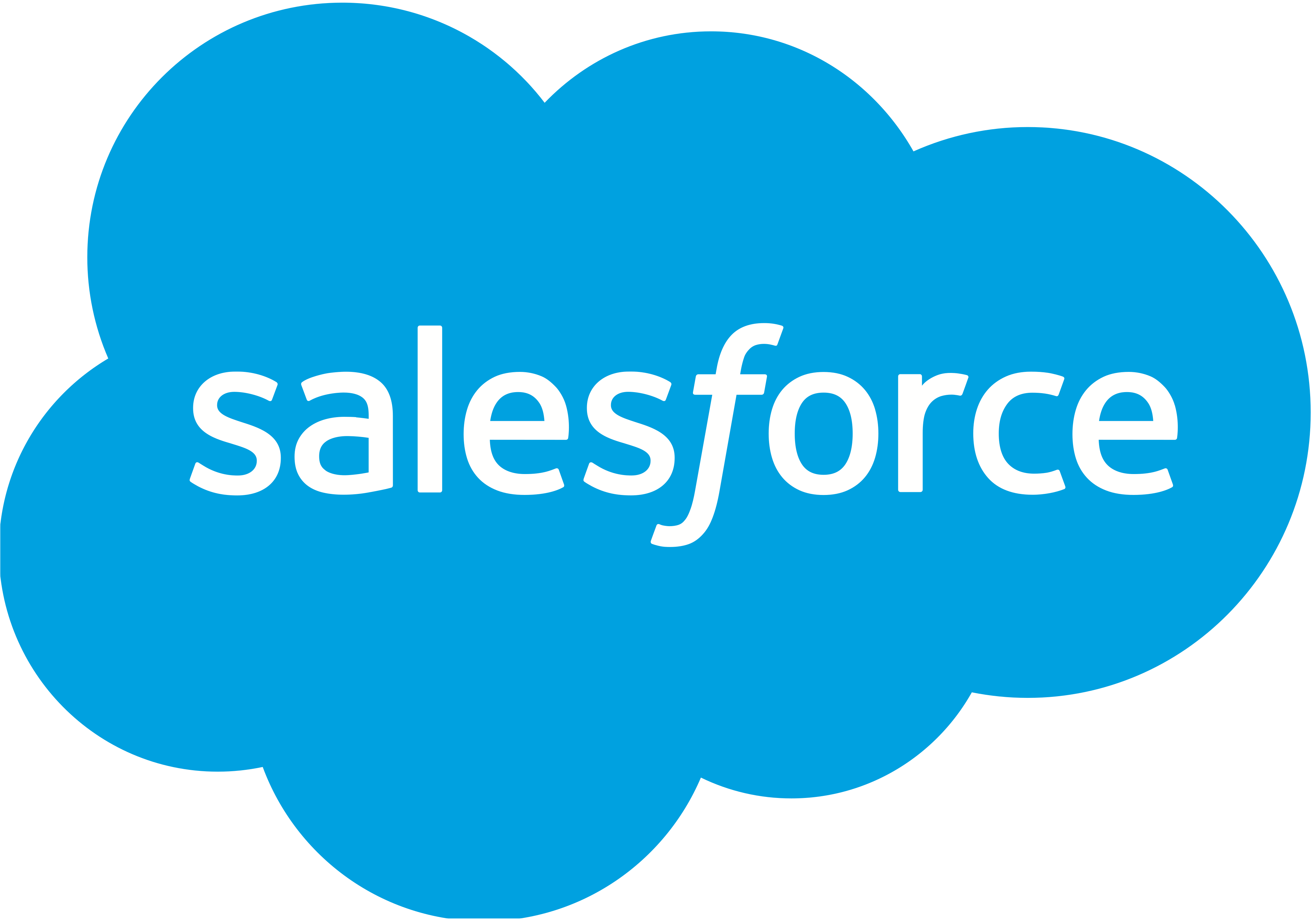}}}
    };
  \end{tikzpicture}%
  \vspace{0.25cm}
}
\makeatother
\hypersetup{pdftitle={BLIP-Live-MoD: Learning to See Modalities on Demand for Proactive Streaming Video Understanding},
  pdfauthor={Dominick Reilly, Kanchana Ranasinghe, Shelby Heinecke, Silvio Savarese, Ran Xu, Juan Carlos Niebles, Srijan Das, Honglu Zhou}}

\begin{document}
\twocolumn[{\centering\preprinttitlecard\par\smallskip}]
\section{Introduction}
\label{sec:intro}
\vspace{-0.2cm}


Multimodal sensing has proven valuable for video understanding~\cite{garcia_cross_modal_distillation,VPN}.
The same holds for egocentric video understanding, which has gained increasing attention with the emergence of wearable assistants such as smart glasses~\cite{EPIC,ego4d,egoexofitness,sener2022assembly101}.
However, the benefits of multimodal sensing have primarily been established in \textit{passive} settings, where models reason over complete video clips.
Recent multimodal large language models (MLLMs) are shifting towards \textit{proactive} streaming, where models continuously observe live video and autonomously decide when to respond or remain silent~\cite{chen2024videollmonline,wang2025proactivevideoqa}.
\begin{figure}[h!]
    \centering
    \includegraphics[width=\linewidth]{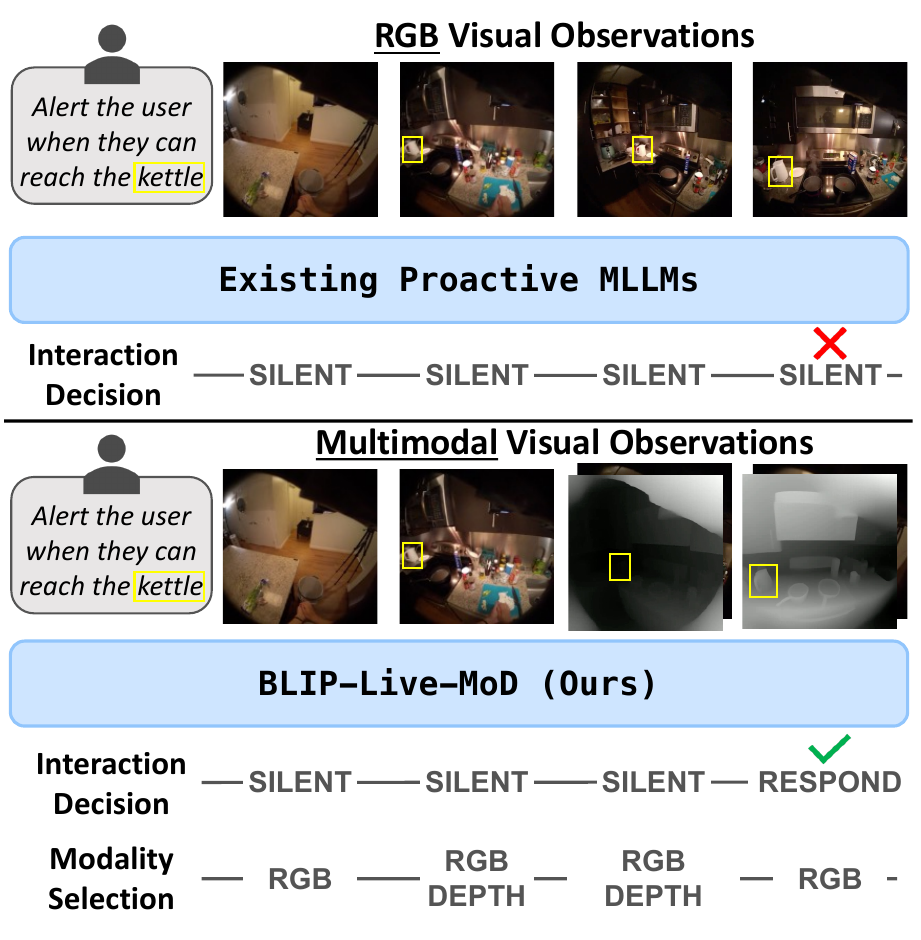}
    \vspace{-0.6cm}
    \caption{\textbf{\methodabbr{} vs. existing proactive MLLMs.} In addition to deciding whether to respond or stay silent, \methodabbr{} additionally decides future modality observations.}
    \label{fig:teaser}
    \vspace{-0.5cm}
\end{figure}
This setting is particularly relevant to wearable assistants that continuously perceive the world from a user's egocentric viewpoint.
Yet, existing proactive MLLMs~\cite{yao2026joyai,li2026videochat3,videostreaming} rely exclusively on a fixed RGB input, overlooking complementary modalities whose benefits have been established in passive video understanding. This raises a fundamental question: \textit{How can multiple sensing modalities be effectively leveraged for proactive streaming video understanding?}


A naive solution is to provide the model with all available modalities at every streaming timestep, but this fails on two fronts.
\textit{(i) Efficiency:} Proactive assistance is particularly relevant to always-on wearable devices operating under strict power budgets~\cite{cai2026colortrigger, engel2023projectaria}. In these settings, each additional modality incurs both a sensing cost from activating its corresponding sensor and a computational cost from processing its observations. As the model operates continuously over the duration of the stream, these costs accumulate over time.
\textit{(ii) Effectiveness:} More modalities do not necessarily translate into better performance. Consistent with prior works integrating additional modalities into MLLMs~\cite{han2024onellm, reilly2026mop}, we observe that naively incorporating all available modalities can even underperform RGB-only perception.
Thus, observing all modalities is not only expensive but can also be counterproductive. We argue that proactive models should instead perceive \textit{modalities on demand}, requiring the ability to both reason over modalities beyond RGB and dynamically select which modalities to observe at each streaming timestep.


Consequently, we propose \textbf{\methodabbr{}}, a multimodal proactive streaming model that decides, at each timestep, both whether to respond and which modalities to observe in the following step (see Fig~\ref{fig:teaser}). \methodabbr{} realizes these capabilities through two components. 
\textbf{1) Probing-based Multimodal Adaptation} 
equips an RGB-only proactive model with a lightweight set of learnable \textit{proactive probes}, with one set of probes for each modality. At each streaming step, these probes query intermediate features of the visual encoder to extract relevant information from the currently observed modalities. The resulting probe representations are incorporated into the streaming history, allowing evidence from earlier steps to inform future decisions. 
\textbf{2) Proactive Modality Control} augments the model's interaction policy with a modality-selection decision: alongside deciding whether to respond or stay silent, the model additionally selects the modality subset to observe at the next streaming step.
We train  \methodabbr{} in two stages, a process we dub \methodabbr{}-Training.
The first stage adapts the model to perceive modalities beyond RGB, while the second teaches it when to perceive them. The challenge is that existing proactive streaming data provides no explicit supervision for which modalities should be observed at each step. Our key insight is to use the model's answer likelihood as a proxy for modality utility: a modality is useful when its inclusion increases the likelihood of the ground-truth response. We operationalize this through Confidence-aware Modality Labeling, which uses the frozen Stage-1 model to evaluate candidate modality subsets and generate per-step selection targets. We evaluate candidate modality subsets and select the highest-scoring subset only when its contribution exceeds that of RGB-only perception by a margin, otherwise retaining RGB-only input.

For evaluation, we introduce \textbf{\benchfull{} (\benchabbr{})}, a test-only benchmark of \textbf{$\approx$ 1K} human-verified gaze and depth-proximity-triggered events derived from EgoExo4D~\cite{cvpr2025egoexo4d}.
Further, we evaluate \methodabbr{} on four additional benchmarks for proactive streaming video understanding. 
Across these benchmarks, \methodabbr{} consistently outperforms fixed-modality variants while maintaining a comparable computational budget, demonstrating that additional modalities need not be observed at every timestep to be beneficial.
On \benchabbr{}, \methodabbr{} achieves 37.0 mean F1, outperforming always-on multimodal perception by 8.8 points. On OVO-Timing, it achieves 37.5 F1, surpassing our backbone VideoChat3-4B by 1.9 points. On ProactiveVideoQA-EGO, it matches always-on multimodal perception (46.3 vs. 46.4 PAUC) while observing half as many frames per step, with an estimated 2.1$\times$ reduction in power consumption.

\noindent We summarize our contributions as follows:

\begin{itemize}
    \item We introduce \textbf{\methodabbr{}}, a proactive streaming video understanding MLLM that combines multimodal perception with proactive, on-demand modality selection.

    \item We propose a training strategy, \textbf{\methodabbr{}-Training}, to learn which modality subsets to observe at each step, using Confidence-aware Modality Labeling to derive selection supervision without requiring explicit annotations.

    \item We introduce \textbf{\benchfull{} (\benchabbr{})}, a benchmark for evaluating modality-dependent proactive perception in egocentric videos. Together with evaluations across five benchmarks spanning egocentric and exocentric settings, we demonstrate the effectiveness of \methodabbr{}, achieving comparable performance to always-on multimodal perception while reducing estimated power consumption by 2.1$\times$
\end{itemize}
\begin{figure*}[t!]
    \centering
    \includegraphics[width=\linewidth]{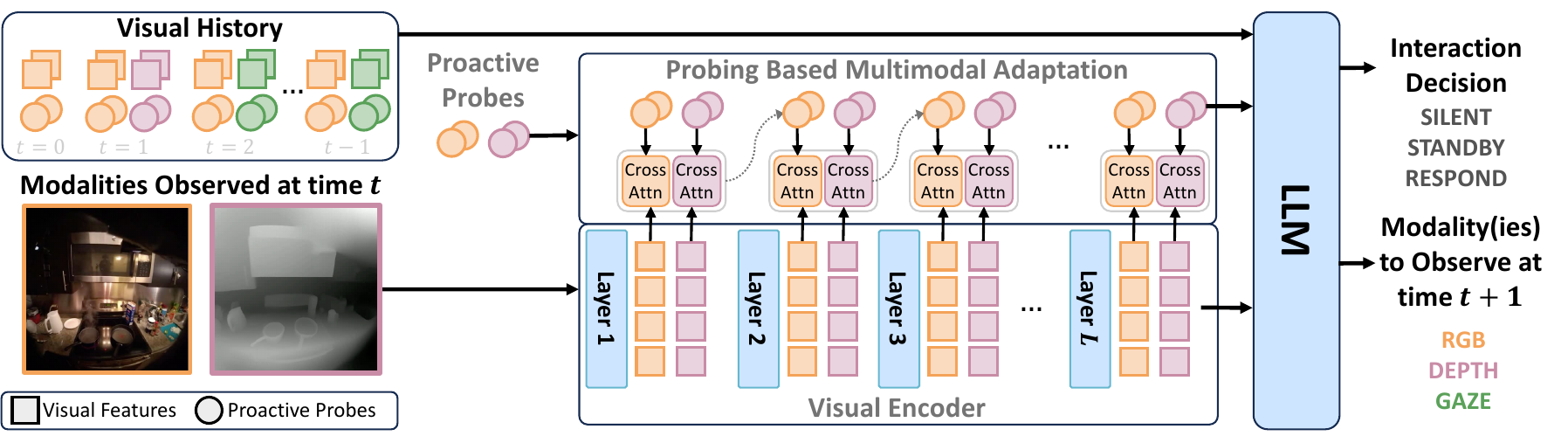}
    \vspace{-0.6cm}
    \caption{\textbf{Overview of \methodabbr{}'s architecture.}}
    \label{fig:method_diag}
    \vspace{-0.5cm}
\end{figure*}

\section{Related Works}
\label{sec:relatedwork}

\noindent\textbf{Adapting MLLMs to New Modalities.}
Recent work extends MLLMs beyond RGB by aligning modality-specific representations with a shared language space or adapting pretrained models to new modalities~\cite{girdhar2023imagebind, zhu2024languagebind, wu2024nextgpt, panagopoulou2024xinstructblip, han2024onellm, yu2025crema, xu2025qwen25omni}. Other approaches incorporate spatial and gaze information to support grounded reasoning and egocentric understanding~\cite{cheng2024spatialrgpt, cai2025spatialbot, yan2024voila, peng2025egogazevqa}, while probe-based methods leverage intermediate encoder representations to learn new modalities~\cite{reilly2026viscop, reilly2026mop}.
These methods primarily focus on enabling multimodal understanding using all available inputs, rather than deciding when additional modalities should be acquired. This distinction is particularly important for continuous perception, where continuously acquiring all available modalities incurs substantial sensing and computational costs.
In contrast, \methodabbr{} adapts multimodal perception to the proactive streaming setting and learns to dynamically select which modality subsets to observe throughout the stream.

\noindent\textbf{Adaptive Modality Selection.}
A separate line of work dynamically selects modalities to improve inference efficiency, ranging from adaptive multimodal fusion and per-query modality selection to systems that trigger expensive sensors based on cheaper observations~\cite{panda2021adamml, xue2023dynmm, hu2024mosel, liu2026perquery, paruchuri2025egotrigger, cai2026colortrigger}. While these methods determine which modalities to process or acquire, they do not address modality selection as part of a proactive interaction policy for streaming videos. In particular, they do not jointly determine what to observe next and when to respond to an ongoing event. \methodabbr{} unifies these decisions, learning to select modalities based on their expected contribution to the response, while continuously monitoring a video stream.

\noindent\textbf{Streaming and Proactive MLLMs.}
Recent MLLMs move beyond offline video understanding to process incoming frames incrementally, maintaining temporal context as a stream unfolds~\cite{chen2024videollmonline, li2026videochat3, wang2025streambridge, zhang2025flashvstream}. More recent proactive models additionally learn when to respond, using mechanisms such as interaction tokens, event gates, and reinforcement learning~\cite{qian2025dispider, zhang2025eyeswideopen, zhang2025proassist, ding2025streammind, zheng2026emgarde, wang2025mmduet, wang2026mmduet2, yan2026proactvl}. However, these approaches generally operate on a fixed set of input modalities, limiting their ability to exploit complementary sensing when an event requires it while avoiding unnecessary observations otherwise. \methodabbr{} extends proactive streaming beyond deciding when to respond, enabling the model to dynamically decide what to observe next.
\section{Preliminaries}
\label{sec:prelim}

We represent a multimodal video stream as $V = \{V_t^{m}\}_{t=1,\dots,T;\,m\in\mathcal{M}}$, where $\mathcal{M}=\{1,\dots,M\}$ indexes the available modalities and $V_t^{m}$ denotes the frames of modality $m$ arriving at time step $t$. Given a user query $q_t$ (which may be empty, i.e., $q_t = \emptyset$, if no query is issued at time $t$), the model processes the stream sequentially, accessing only observations available through time $t$.

Most existing proactive models use a single modality, RGB ($M=1$). At each step, a visual encoder $E$ and a visual connector $g_v$ map the incoming RGB frames to visual tokens, $Z_t^{\mathrm{RGB}}=g_v\big(E(V_t^{\mathrm{RGB}})\big)$. Following~\cite{li2026videochat3}, the LLM processes these tokens, the query $q_t$, and the history $H_t$ of previous visual tokens, queries, and outputs to predict an interaction decision:
\setlength{\abovedisplayskip}{3pt}
\setlength{\belowdisplayskip}{3pt}
\begin{equation}
    D_t=\mathrm{LLM}(Z_t^{\mathrm{RGB}},q_t,H_t),
    \label{eq:prelim_decision}
\end{equation}
where interaction decision $D_t\in\{\texttt{</Silence>},\allowbreak \texttt{</Standby>},\allowbreak \texttt{</Response>}\}$ indicates no task-relevant evidence, insufficient evidence, or sufficient evidence to answer, respectively. When $D_t=\texttt{</Standby>}$, the model sees high-resolution visual observations in the next step. The model generates an answer when $D_t=\texttt{</Response>}$.

\noindent\textbf{Training objective.}
The model is trained with teacher forcing on streams annotated with a target decision $D_t^\star$ at every step. Let $o_t$ denote the tokens output at step $t$, consisting of $D_t^\star$, followed by the ground-truth response whenever $D_t^\star=\texttt{</Response>}$. The model is optimized with a masked autoregressive loss~\cite{li2026videochat3}:
\begin{equation}
    \mathcal{L}_{\mathrm{AR}}
    =
    - \sum_{t=1}^{T} m^{D}_t
    \log p_\theta \!\left( o_t \mid Z^{\mathrm{RGB}}_t,\, q_t,\, H_t \right),
    \label{eq:ar_loss}
\end{equation}
where $m^{D}_t \in \{0,1\}$ guides which steps are supervised. Since streams are dominated by repeated \texttt{</Silence>} decisions, supervising every step biases the model toward silence, while supervising only decision changes allows it to predict decisions from the preceding pattern alone~\cite{li2026videochat3}. The mask therefore retains every transition $\mathcal{T}^{D} = \{t \mid D^\star_t \neq D^\star_{t-1}\}$ together with an equal number of steps $\tilde{\mathcal{K}}^{D}$ sampled uniformly from the holds $\mathcal{K}^{D} = \{t \mid D^\star_t = D^\star_{t-1}\}$. Thus,

\begin{equation}
    m^{D}_t =
    \begin{cases}
        1, & \text{if } t \in \mathcal{T}^{D} \cup \tilde{\mathcal{K}}^{D}, \\
        0, & \text{otherwise}.
    \end{cases}
    \label{eq:decision_mask}
\end{equation}


\vspace{-0.15cm}
\section{Method}
\label{sec:method}
\vspace{-0.15cm}
We introduce \textbf{\methodabbr}, a native multimodal proactive streaming model that decides which modalities to observe as it processes a video stream. At each time step, \methodabbr{} jointly decides whether to respond or stay silent, as well as which modalities it will observe in the subsequent time step. Achieving this requires two capabilities absent from existing proactive models: perceiving modalities beyond only RGB, and deciding at each step which of them to observe. \methodabbr{} achieves these capabilities through two key components: \textbf{1) Probing-based Multimodal Adaptation}, which equips an RGB-only proactive model with \textit{proactive probes} that help the model to perceive any subset of modalities; and \textbf{2) Proactive Modality Control}, which extends the model's per-step decisions to also select the modalities to be observed in the next step. Furthermore, to train \methodabbr{}, we propose \textbf{\methodabbr{}-Training}, a two-stage training strategy that first teaches the model to perceive additional modalities, and then to decide which of them to observe at each step.

\subsection{Probing-based Multimodal Adaptation}
\label{sec:method_adaptation}
Given an RGB-only proactive MLLM, we extend its input to any subset $\mathcal{S}_t \subseteq \mathcal{M}$ of modalities observed at step $t$, encoding each with the shared visual encoder and connector, $Z^{m}_t = g_v\big(E(V^{m}_t)\big)$ for $m \in \mathcal{S}_t$. Inspired by visual probing~\cite{reilly2026viscop}, we augment the encoder $E$ with \textit{proactive probes} (\cref{fig:method_diag}): for each modality $m$, a small set of learnable tokens $P^{m} \in \mathbb{R}^{K \times d}$ queries every layer of the visual encoder, learning to extract relevant signals from its intermediate representations, as illustrated in \cref{fig:method_diag}.
Two properties tailor these probes to the proactive setting: they are applied causally at every step of the video stream, and the probes of any modality subset can be composed for multimodal understanding.

\noindent\textbf{Per-step probing.}
At each step $t$, the probes observe only the frames being streamed at that step. Denoting $F^{m}_{t,l}$ as the hidden states of the $l$-th encoder layer, the probes are updated layer by layer through cross-attention ($\mathrm{CA}$), with probes serving as the queries and hidden states serving as keys and values:
\begin{equation}
    P^{m}_{t,l} = \mathrm{CA}^{m,l}\big(P^{m}_{t,l-1},\, F^{m}_{t,l}\big), \quad l = 1, \dots, L
    \label{eq:probes}
\end{equation}
where the probes at layer $0$ are initialized by the learned probes at every step, \ie $P^{m}_{t,0} = P^{m}$.

\begin{figure*}[t]
    \centering
    \includegraphics[width=\linewidth]{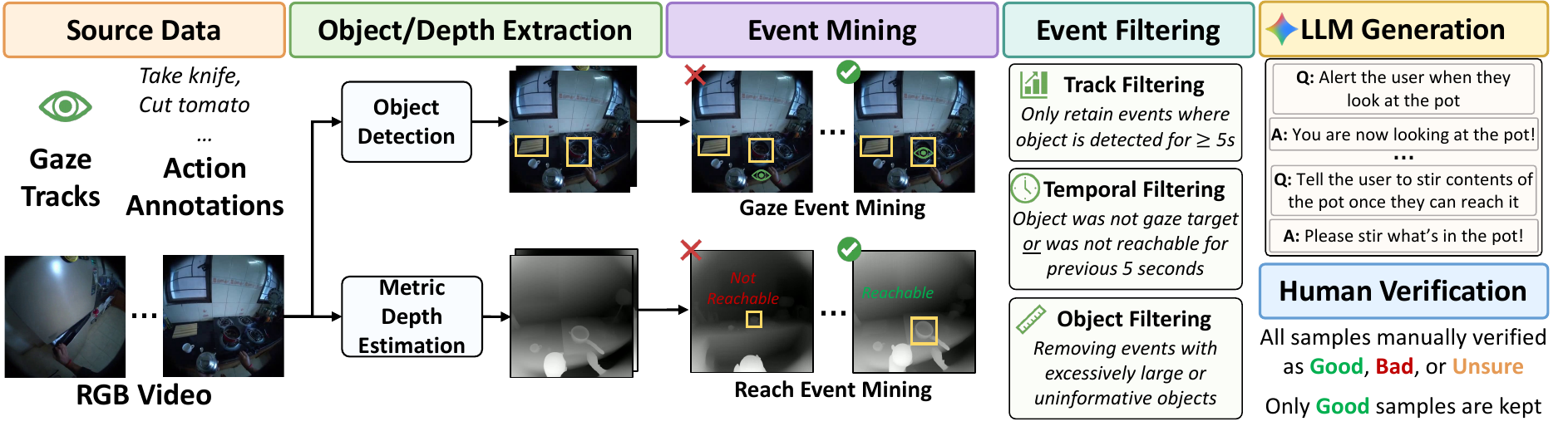}
    \vspace{-0.75cm}
    \caption{\textbf{Overview of the \benchabbr{} construction pipeline.} Object tracks, gaze annotations, and depth estimates identify candidate events. The surrounding action provides context for generating a query and reference response. Human annotators verify the event onset, and only samples rated Good enter the benchmark.}
    \label{fig:bench_data_curation}
    \vspace{-0.4cm}
\end{figure*}

\noindent\textbf{Composable multimodal probing.}
After the final layer, a shared probe connector $g_p$ maps each modality's probes into the LLM embedding space, $Z^{p,m}_t = g_p\big(P^{m}_{t,L}\big)$. Since each modality contributes its own probe tokens, the probes of any subset compose directly, and the LLM reasons jointly over all observed modalities:
\begin{equation}
    D_t = \mathrm{LLM}\big([Z^{m}_t,\, Z^{p,m}_t]_{m \in \mathcal{S}_t},\, q_t,\, H_t\big)
    \label{eq:mod_input}
\end{equation}
where $H_t$ now contains the visual tokens and probes of the modalities observed at each previous step, giving the model a per-step record of multimodal evidence.
After training (detailed in \cref{sec:promod-training}), we refer to this adapted model as \methodbackbone{}. \methodbackbone{} can perceive any given subset of modalities but does not yet decide which subset to observe at each step, a capability introduced in the following section.

\subsection{Proactive Modality Control}
\label{sec:method_control}
Building on \methodbackbone{}, we introduce Proactive Modality Control to enable the model to dynamically select which modalities to observe throughout the video stream.
At each step, alongside its interaction decision, the model decides the subset $\mathcal{S}_{t+1}$ it will observe at the following step:
\begin{equation}
    (D_t,\, \mathcal{S}_{t+1}) = \mathrm{LLM}\big([Z^{m}_t,\, Z^{p,m}_t]_{m \in \mathcal{S}_t},\, q_t,\, H_t\big),
    \label{eq:mod_control}
\end{equation}
where $S_{t+1}$ can be any of the seven nonempty subsets of $\mathcal{M}$, including those that omit RGB.
We express this selection decision as text in the model's output. Each modality $m \in \mathcal{M}$ is assigned a name (\eg, \texttt{RGB}, \texttt{depth}, \texttt{gaze}), and a subset $\mathcal{S} = \{m_1, \dots, m_k\}$ is serialized as
\begin{equation}
    \sigma(\mathcal{S}) = \texttt{<mod>}\, m_1, \dots, m_k\, \texttt{</mod>},
    \label{eq:mod_span}
\end{equation}
with modalities listed in a fixed canonical order so that each subset has a unique serialization. The model emits $\sigma(\mathcal{S}_{t+1})$ immediately after its interaction decision to ensure selection is conditioned on the interaction decision made at the same step.
This selection closes the loop between when to speak and what to perceive, $\mathcal{S}_{t+1}$ determines which modalities are encoded and probed at step $t+1$, and $H_t$ therefore contains only the tokens of the modalities the model chose to observe. In the first time step, the model observes \texttt{RGB}, \ie $\mathcal{S}_1 = \{\mathrm{RGB}\}$, the model's own predictions determine its visual input at every subsequent step, allowing it to select the modality subset best suited to the query and evidence accumulated in the history, including subsets that omit RGB.

\subsection{Proactive Modality on Demand Training}
\label{sec:promod-training}
\methodabbr{} is trained following a two-stage training pipeline. In Stage 1, the model learns multimodal perception, enabling it to perceive additional modalities beyond RGB. In Stage 2, the model learns modality selection, enabling it to decide which modalities to observe next.

\noindent\textbf{Stage 1: Multimodal Perception.}
For the proactive probes to perceive modalities beyond RGB while retaining the model's proactive behavior, we train on a mixture of RGB-only proactive streaming data and offline multimodal instruction-following data. 
For each offline example, RGB is always included, while depth and gaze are independently included with probability 0.5, exposing the model to all four RGB-containing modality subsets. This stage adapts the model to multimodal perception without requiring it to make selection decisions. In Stage 2, the model learns to select among all seven nonempty modality subsets at each streaming step.
We optimize the masked autoregressive loss $\mathcal{L}_{\mathrm{AR}}$ (\cref{eq:ar_loss}), which for offline examples reduces to standard next-token prediction on the ground-truth response.

\noindent\textbf{Stage 2: Modality Selection.}
No existing annotations indicate which modalities to observe at each step. We therefore derive per-step targets $\mathcal{S}^\star_t$ from the Stage-1 model and train the model to predict them.

\noindent\textit{Confidence-aware Modality Labeling.}
We use the frozen Stage-1 model as a teacher to estimate the evidence each modality subset provides for answering the query. Given a stream with query $q$, ground-truth response $y$, and a step $t$ between the query and the response, we supply the observations $V_t^{\mathcal{S}}=\{V_t^{m}\}_{m\in\mathcal{S}}$ of a candidate subset $\mathcal{S}$, force the \texttt{</Response>} decision, and score $y$ with $s(\cdot)$, the geometric mean of its teacher-forced token probabilities. The contribution of $\mathcal{S}$ is measured relative to a text-only input:
\begin{equation}
\begin{aligned}
C_t(\mathcal{S}) = {}&
s\big(y \mid q, V_t^{\mathcal{S}}, \texttt{</Response>}\big) \\
&- s\big(y \mid q, \texttt{</Response>}\big).
\end{aligned}
\label{eq:mod_contribution}
\end{equation}
Importantly, $C_t(S)$ measures the utility of a modality subset
for answer prediction, rather than the model's confidence that a
response should be issued at timestep $t$. We compute this score
by conditioning on the response marker and measuring how much
the visual evidence in $V_t^S$ improves the likelihood of the
ground-truth answer relative to the text-only baseline. This
isolates the contribution of each modality subset to identifying
the relevant evidence, independently of the decision of when
to respond.

Let $\hat{\mathcal{S}}_t = \arg\max_{\mathcal{S}\in\mathcal{A}} C_t(\mathcal{S})$, where $\mathcal{A}$ contains the nonempty subsets of modalities available in the stream. However, we avoid switching modalities on small score differences by selecting an alternative to RGB only when its contribution exceeds that of RGB by a small margin $\epsilon$:
\begin{equation}
\mathcal{S}_t^\star =
\begin{cases}
\hat{\mathcal{S}}_t,
& C_t(\hat{\mathcal{S}}_t)
  > C_t(\{\mathrm{RGB}\})+\epsilon, \\
\{\mathrm{RGB}\}, & \text{otherwise}.
\end{cases}
\label{eq:mod_label}
\vspace{-0.1cm}
\end{equation}

\noindent\textit{Selection Objective.}
We construct streaming examples from which the observations at each step follow the targets, \ie, $\mathcal{S}_t = \mathcal{S}^\star_t$, and denote the inputs at step $t$ by $x_t = \big([Z^{m}_t, Z^{p,m}_t]_{m\in\mathcal{S}^\star_t}, q_t, H_t\big)$. Each target $\mathcal{S}^\star_{t+1}$ supervises the span emitted at step $t$:
\begin{equation}
    \mathcal{L}_{\mathrm{sel}}
    =
    - \sum_{t=1}^{T} m^{\mathcal{S}}_t
    \log p_\theta \!\left( \sigma(\mathcal{S}^\star_{t+1}) \mid x_t,\, D^\star_t \right).
    \label{eq:sel_loss}
\end{equation}
Since modality changes need not coincide with changes in the interaction decision, $\mathcal{L}_{\mathrm{sel}}$ uses its own mask $m^{\mathcal{S}}_t$, built from the target modality sequence. 
This sequence is dominated by holds, where the selected modalities do not change between adjacent steps. Supervising every step equally would bias $\mathcal{L}_{\mathrm{sel}}$ toward predicting holds, so $m^{\mathcal{S}}_t$ retains all transition positions $\mathcal{T}^{\mathcal{S}} = \{t \mid \mathcal{S}^\star_{t+1} \neq \mathcal{S}^\star_{t}\}$ together with an equal number of hold positions $\tilde{\mathcal{K}}^{\mathcal{S}}$, sampled uniformly from $\mathcal{K}^{\mathcal{S}} = \{t \mid \mathcal{S}^\star_{t+1} = \mathcal{S}^\star_{t}\}$:
\begin{equation}
    m^{\mathcal{S}}_t =
    \begin{cases}
        1, & \text{if } t \in \mathcal{T}^{\mathcal{S}} \cup \tilde{\mathcal{K}}^{\mathcal{S}}, \\
        0, & \text{otherwise}.
    \end{cases}
    \label{eq:sel_mask}
\end{equation}
The model is trained with $\mathcal{L} = \mathcal{L}_{\mathrm{AR}} + \mathcal{L}_{\mathrm{sel}}$, where $\mathcal{L}_{\mathrm{AR}}$ is computed on the inputs $x_t$. Here, $\mathcal{L}_{\mathrm{sel}}$ uses confidence-aware labels to identify modality subsets that provide useful evidence for answering the query, while $\mathcal{L}_{\mathrm{AR}}$ uses the interaction mask to supervise whether to remain silent, wait, or respond at each timestep.
At inference, the targets are replaced by the model's own predictions, which determine its observations at each subsequent step.

\begin{table*}[tbp]
    \renewcommand{\arraystretch}{1.1}
    \centering
    \caption{\textbf{Results on egocentric benchmarks.} R, D, and G denote RGB, depth, and gaze. All scores are percentages, F1 for \benchabbr{} (Mean F1 averages Gaze and Reach), accuracy for StreamGaze, and PAUC for ProactiveVideoQA. We \textbf{bold} the best performing model in the native proactive models category and \underline{underline} the second best.}
    \vspace{-0.2cm}
    \label{tab:ego-combined-results}
    \begin{subtable}[t]{0.4\linewidth}
        \centering
        \caption{\benchabbr{}}
        \vspace{-0.1cm}
        \label{tab:ego-combined-ourbench}
        \resizebox{\linewidth}{!}{
        \setlength{\tabcolsep}{2pt}
        \begin{tabular}{lc|ccc}
            \hline
            \multirow{2}{*}{\textbf{Model}} & \multirow{2}{*}{\textbf{Input}} & \textbf{Gaze} & \textbf{Reach} & \textbf{Mean} \\
            & & \textbf{F1} & \textbf{F1} & \textbf{F1} \\
            \hline
        \multicolumn{5}{c}{\cellcolor{gray!20}\textit{Proprietary Models}} \\
        Gemini-3.8-Flash~\cite{google2026gemini38flash} & R & 29.2 & 15.2 & 22.2 \\
        GPT-4.1~\cite{openai2025gpt41} & R & 23.2 & 15.5 & 19.4 \\
        GPT-6 Sol~\cite{openai2026gpt6solluna} & R & 30.5 & 24.4 & 27.4 \\
        \hline
        \multicolumn{5}{c}{\cellcolor{gray!20}\textit{Non-native Proactive Models}} \\
        Qwen2.5-VL-7B~\cite{bai2025qwen25vl} & R & 6.8 & 13.3 & 10.1 \\
        Qwen3-VL-8B~\cite{bai2025qwen3vl} & R & 9.0 & 11.4 & 10.2 \\
        InternVL3.5-8B~\cite{wang2025internvl35} & R & 7.2 & 7.1 & 7.1 \\
        Em-Garde~\cite{zheng2026emgarde} & R & 23.8 & 26.5 & 25.2 \\
        \hline
        \multicolumn{5}{c}{\cellcolor{gray!20}\textit{Native Proactive Models}} \\
        MMDuet2~\cite{wang2026mmduet2} & R & 6.3 & 13.6 & 9.9 \\
        VideoLLM-Online~\cite{chen2024videollmonline} & R & 7.8 & 12.2 & 10.0 \\
        \multirow{2}{*}{VideoChat3-4B~\cite{li2026videochat3}} & R & 31.2 & 33.6 & 32.4 \\
        & R+D+G & 19.9 & 23.3 & 21.6 \\
        \hline
        \multirow{4}{*}{\shortstack[l]{\textbf{\methodbackbone{}} \textbf{(Ours)}}} & R & 32.3 & \underline{39.3} & 35.8 \\
        & D & 31.4 & 36.7 & 34.0 \\
        & G & \underline{32.8} & 39.2 & \underline{36.0} \\
        & R+D+G & 26.3 & 30.0 & 28.2 \\
        \rowcolor{LightBlue} \textbf{\methodabbr{} (Ours)} & Dynamic & \textbf{33.8} & \textbf{40.1} & \textbf{37.0} \\
        \hline
        \end{tabular}}
    \end{subtable}\hfill
    \begin{subtable}[t]{0.305\linewidth}
        \centering
        \caption{StreamGaze}
        \vspace{-0.1cm}
        \label{tab:ego-combined-streamgaze}
        \resizebox{\linewidth}{!}{
        \setlength{\tabcolsep}{2pt}
        \begin{tabular}{lc|cc}
            \hline
            \multirow{2}{*}{\textbf{Model}} & \multirow{2}{*}{\textbf{Input}} & \multirow{2}{*}{\textbf{GTA}} & \multirow{2}{*}{\textbf{OAA}} \\
            & & & \\
            \hline
        \multicolumn{4}{c}{\cellcolor{gray!20}\textit{Proprietary Models}} \\
        GPT-4o~\cite{openai2024gpt4o} & R+G & 59.7 & 14.9 \\
        Claude Sonnet 4~\cite{anthropic2025claude4} & R+G & 53.5 & 35.0 \\
        Claude Opus 4~\cite{anthropic2025claude4} & R+G & 46.6 & 49.0 \\
        \hline
        \multicolumn{4}{c}{\cellcolor{gray!20}\textit{Non-native Proactive Models}} \\
        Qwen2.5-VL-7B~\cite{bai2025qwen25vl} & R+G & 48.6 & 40.7 \\
        InternVL3.5-8B~\cite{wang2025internvl35} & R+G & 37.3 & 5.1 \\
        EgoGPT-7B~\cite{yang2025egolife} & R+G & 25.0 & 19.4 \\
        VITA-1.5-7B~\cite{fu2025vita15} & R+G & 35.1 & 26.7 \\
        MiniCPM-V-8B~\cite{yao2024minicpmv} & R+G & 48.0 & 21.6 \\
        Kangaroo-7B~\cite{liu2024kangaroo} & R+G & 24.2 & 19.8 \\
        Dispider-7B~\cite{qian2025dispider} & R+G & 25.2 & 26.1 \\
        Flash-VStream-7B~\cite{zhang2024flashvstream} & R+G & 44.3 & 21.7 \\
        \hline
        \multicolumn{4}{c}{\cellcolor{gray!20}\textit{Native Proactive Models}} \\
        ViSpeak-7B~\cite{fu2025vispeak} & R+G & 63.5 & 45.8 \\
        VideoLLM-Online~\cite{chen2024videollmonline} & R+G & 45.8 & 33.3 \\
        VideoChat3-4B~\cite{li2026videochat3} & R & 51.4 & 52.8 \\
        VideoChat3-4B~\cite{li2026videochat3} & R+G & 56.3 & \underline{57.3} \\
        \hline
        \multirow{3}{*}{\shortstack[l]{\textbf{\methodbackbone{}} \textbf{(Ours)}}} & R & 63.1 & 56.1 \\
        & G & 63.2 & 53.0 \\
        & R+G & \underline{64.2} & 56.1 \\
        \rowcolor{LightBlue} \textbf{\methodabbr{} (Ours)} & Dynamic & \textbf{66.6} & \textbf{62.8} \\
        \hline
        \end{tabular}}
    \end{subtable}\hfill
    \begin{subtable}[t]{0.29\linewidth}
        \centering
        \caption{ProactiveVideoQA-EGO}
        \vspace{-0.1cm}
        \label{tab:ego-combined-pvqa}
        \resizebox{\linewidth}{!}{
        \setlength{\tabcolsep}{2pt}
        \begin{tabular}{lc|ccc}
            \hline
            \multirow{2}{*}{\textbf{Model}} & \multirow{2}{*}{\textbf{Input}} & \multicolumn{3}{c}{$\boldsymbol{\omega}$} \\
            & & $\boldsymbol{0.0}$ & $\boldsymbol{0.5}$ & $\boldsymbol{1.0}$ \\
            \hline
        \multicolumn{5}{c}{\cellcolor{gray!20}\textit{Proprietary Models}} \\
        GPT-4.1~\cite{openai2025gpt41} & R & 53.6 & 58.8 & 64.0 \\
        GPT-4.1-mini~\cite{openai2025gpt41} & R & 59.1 & 65.8 & 72.5 \\
        Gemini-1.5-Pro~\cite{geminiteam2024gemini15} & R & 47.0 & 49.7 & 52.4 \\
        Gemini-2.0-Flash~\cite{pichai2024gemini20} & R & 49.4 & 53.7 & 57.9 \\
        \hline
        \multicolumn{5}{c}{\cellcolor{gray!20}\textit{Non-native Proactive Models}} \\
        InternVL2.5-8B~\cite{chen2025internvl25} & R & 52.1 & 57.8 & 63.6 \\
        LongVA-7B~\cite{zhang2025longva} & R & 34.5 & 37.4 & 40.2 \\
        Qwen2.5-VL-7B~\cite{bai2025qwen25vl} & R & 42.8 & 46.5 & 50.3 \\
        IXC2.5-7B~\cite{zhang2024internlmxcomposer25} & R & 43.0 & 50.3 & 57.6 \\
        Em-Garde~\cite{zheng2026emgarde} & R & -- & 52.3 & -- \\
        Qwen3-VL-4B~\cite{bai2025qwen3vl} & R & 25.0 & 25.0 & 25.0 \\
        VST~\cite{guan2026vst} & R & -- & 25.0 & -- \\
        \hline
        \multicolumn{5}{c}{\cellcolor{gray!20}\textit{Native Proactive Models}} \\
        VideoLLM-Online~\cite{chen2024videollmonline} & R & 25.0 & 25.0 & 25.1 \\
        MMDuet~\cite{wang2025mmduet} & R & \textbf{44.0} & 46.0 & 47.9 \\
        MMDuet-2~\cite{wang2026mmduet2} & R & -- & 33.6 & -- \\
        AURA-8B~\cite{lu2026aura} & R & 25.8 & 26.0 & 26.3 \\
        JoyAI-VL-Interaction-8B~\cite{yao2026joyai} & R & 26.7 & 27.2 & 27.7 \\
        Mage-VL-4B~\cite{yang2026magevl} & R & 24.9 & 24.9 & 24.9 \\
        ThinkStream~\cite{liu2026thinkstream} & R & -- & 24.5 & -- \\
        VideoChat3-4B~\cite{li2026videochat3} & R & 29.6 & 31.2 & 32.8 \\
        \hline
        \multirow{4}{*}{\shortstack[l]{\textbf{\methodbackbone{}} \textbf{(Ours)}}} & R & 36.2 & 40.3 & 44.4 \\
        & D & 29.5 & 31.3 & 33.2 \\
        & G & 35.6 & 39.8 & 44.1 \\
        & R+D+G & \underline{41.0} & \textbf{46.4} & \textbf{51.9} \\
        \rowcolor{LightBlue} \textbf{\methodabbr{} (Ours)} & Dynamic & 40.8 & \underline{46.3} & \underline{51.8} \\
        \hline
        \end{tabular}}
    \end{subtable}
    \vspace{-0.3cm}
\end{table*}

\section{\benchfull{}}
\label{sec:our_bench}

We introduce \benchfull{} (\benchabbr{}), a benchmark for evaluating modality-dependent proactive perception in egocentric video, with events triggered by gaze and depth-based reachability. \benchabbr{} consists of samples in which an object-specific query is presented before the onset of the corresponding event. For example, a query may ask the model to alert the wearer when a particular object comes within reach. We consider two event categories: \emph{reach}, when an object crosses a depth threshold approximating the wearer's immediate reach, and \emph{gaze}, when an object becomes the wearer's gaze target. We refer to the timestamp at which either of these conditions first occurs as the \emph{event onset}.
During streaming, the model must monitor the video stream and respond when the queried event occurs. Each event is annotated with a gold response window beginning at its onset and ending when the object is no longer present in the scene, subject to temporal bounds. A response is considered correct if it falls within this window. Examples from \benchabbr{} are presented in the appendix.

\noindent\textbf{Identifying event onsets.}
We construct \benchabbr{} from 151 egocentric takes of cooking and health activities in the EgoExo4D validation split~\cite{cvpr2025egoexo4d}. As shown in \cref{fig:bench_data_curation}, we track objects in the RGB video, associate the tracks with the wearer's gaze, and estimate camera-to-object distance using Depth Anything V2~\cite{yang2024depthanythingv2}. For a gaze event, the target must have been visible for the preceding five seconds without being the wearer's gaze target. For a reach event, it must have been visible but outside the reach threshold for those five seconds, then remain within reach for at least three seconds. These criteria distinguish a shift in gaze or reachability from an object simply entering the frame.

\begin{table*}[tbp]
    \renewcommand{\arraystretch}{1.1}
    \centering
    \caption{\textbf{Results on exocentric benchmarks.} R and D denote RGB and depth. OVO-Timing reports precision, recall, and F1, and ProactiveVideoQA-WEB reports PAUC at three values of $\omega$. All scores are percentages. We \textbf{bold} the best performing model in the native proactive models category and \underline{underline} the second best.}
    \vspace{-0.3cm}
    \label{tab:exo-combined-results}
    \begin{subtable}[t]{0.7\textwidth}
        \centering
        \caption{OVO-Timing}
        \vspace{-0.1cm}
        \label{tab:exo-combined-ovo}
        \resizebox{\linewidth}{!}{
        \setlength{\tabcolsep}{2pt}
        \begin{tabular}{lc|ccc|ccc|ccc|c}
            \hline
            \multirow{2}{*}{\textbf{Model}} & \multirow{2}{*}{\textbf{Input}} & \multicolumn{3}{c|}{\textbf{CRR}} & \multicolumn{3}{c|}{\textbf{REC}} & \multicolumn{3}{c|}{\textbf{SSR}} & \multirow{2}{*}{\shortstack{\textbf{Mean}\\\textbf{F1}}} \\
            & & \textbf{P} & \textbf{R} & \textbf{F1} & \textbf{P} & \textbf{R} & \textbf{F1} & \textbf{P} & \textbf{R} & \textbf{F1} & \\
            \hline
        \multicolumn{12}{c}{\cellcolor{gray!20}\textit{Non-native Proactive Models}} \\
        Flash-VStream~\cite{zhang2024flashvstream} & R & 5.2 & 6.3 & 5.7 & 7.5 & 3.5 & 4.7 & 9.5 & 2.5 & 3.9 & 4.8 \\
        StreamForest~\cite{zeng2025streamforest} & R & 2.1 & 2.1 & 2.1 & 28.9 & 30.5 & 29.7 & 13.7 & 8.0 & 10.1 & 14.0 \\
        Em-Garde~\cite{zheng2026emgarde} & R & 18.2 & 47.9 & 26.4 & 39.7 & 47.3 & 43.2 & 14.9 & 54.9 & 23.4 & 31.0 \\
        Qwen3-VL-4B~\cite{bai2025qwen3vl} & R & 16.6 & 62.5 & 26.2 & 30.0 & 71.4 & 42.2 & 12.9 & 43.8 & 19.9 & 29.4 \\
        VST~\cite{guan2026vst} & R & 4.7 & 18.8 & 7.5 & 9.6 & 95.0 & 17.5 & 3.8 & 2.9 & 3.3 & 9.4 \\
        \hline
        \multicolumn{12}{c}{\cellcolor{gray!20}\textit{Native Proactive Models}} \\
        VideoLLM-Online~\cite{chen2024videollmonline} & R & 2.1 & 2.1 & 2.1 & 16.5 & 7.4 & 10.2 & 6.9 & 11.1 & 8.5 & 6.9 \\
        AURA-8B~\cite{lu2026aura} & R & 3.0 & \textbf{70.8} & 5.8 & 13.2 & 39.4 & 19.8 & 5.5 & 13.5 & 7.8 & 11.1 \\
        JoyAI-VL-Interaction-8B~\cite{yao2026joyai} & R & 8.5 & \underline{52.1} & 14.6 & 25.2 & \textbf{64.6} & 36.2 & 5.8 & 23.6 & 9.3 & 20.0 \\
        Mage-VL-4B~\cite{yang2026magevl} & R & 8.7 & 41.7 & 14.5 & 27.3 & 38.3 & 31.9 & 11.2 & \underline{54.2} & 18.6 & 21.7 \\
        ThinkStream~\cite{liu2026thinkstream} & R & 3.1 & 18.8 & 5.3 & 31.5 & 23.0 & 26.6 & 3.7 & 49.6 & 6.8 & 12.9 \\
        VideoChat3-4B~\cite{li2026videochat3} & R & \underline{32.1} & 41.7 & \underline{36.3} & \underline{47.1} & 44.2 & \underline{45.6} & \underline{17.1} & 46.0 & \underline{24.9} & \underline{35.6} \\
        \hline
        \multirow{3}{*}{\shortstack[l]{\textbf{\methodbackbone{}} \textbf{(Ours)}}} & R & 30.7 & 37.5 & 33.8 & 46.4 & 34.2 & 39.4 & \textbf{21.5} & 42.5 & \textbf{28.6} & 33.9 \\
        & D & 24.8 & 31.3 & 27.7 & 39.5 & 28.3 & 33.0 & 15.9 & 31.8 & 21.2 & 27.3 \\
        & R+D & 23.1 & 33.3 & 27.3 & 42.0 & \underline{48.0} & 44.8 & 13.2 & \textbf{68.1} & 22.1 & 31.4 \\
        \rowcolor{LightBlue} \textbf{\methodabbr{} (Ours)} & Dynamic & \textbf{37.7} & 47.9 & \textbf{42.2} & \textbf{48.1} & 46.5 & \textbf{47.3} & 15.8 & 42.1 & 23.0 & \textbf{37.5} \\
        \hline
        \end{tabular}}
    \end{subtable}\hfill
    \begin{subtable}[t]{0.3\textwidth}
        \centering
        \caption{ProactiveVideoQA-WEB}
        \vspace{-0.1cm}
        \label{tab:exo-combined-pvqa}
        \resizebox{\linewidth}{!}{
        \setlength{\tabcolsep}{2pt}
        \begin{tabular}{lc|ccc}
            \hline
            \multirow{2}{*}{\textbf{Model}} & \multirow{2}{*}{\textbf{Input}} & \multicolumn{3}{c}{$\boldsymbol{\omega}$} \\
            & & $\boldsymbol{0.0}$ & $\boldsymbol{0.5}$ & $\boldsymbol{1.0}$ \\
            \hline
        \multicolumn{5}{c}{\cellcolor{gray!20}\textit{Proprietary Models}} \\
        GPT-4.1~\cite{openai2025gpt41} & R & 44.6 & 51.7 & 58.9 \\
        GPT-4.1-mini~\cite{openai2025gpt41} & R & 41.2 & 47.8 & 54.5 \\
        Gemini-1.5-Pro~\cite{geminiteam2024gemini15} & R & 37.1 & 42.1 & 47.0 \\
        Gemini-2.0-Flash~\cite{pichai2024gemini20} & R & 36.1 & 41.0 & 45.9 \\
        \hline
        \multicolumn{5}{c}{\cellcolor{gray!20}\textit{Non-native Proactive Models}} \\
        InternVL2.5-8B~\cite{chen2025internvl25} & R & 41.6 & 48.2 & 54.9 \\
        LongVA-7B~\cite{zhang2025longva} & R & 39.3 & 47.2 & 55.1 \\
        Qwen2.5-VL-7B~\cite{bai2025qwen25vl} & R & 45.7 & 52.7 & 59.8 \\
        IXC2.5-7B~\cite{zhang2024internlmxcomposer25} & R & 43.0 & 50.3 & 57.6 \\
        Em-Garde~\cite{zheng2026emgarde} & R & -- & 44.3 & -- \\
        Qwen3-VL-4B~\cite{bai2025qwen3vl} & R & 38.5 & 42.4 & 46.3 \\
        VST~\cite{guan2026vst} & R & -- & 21.1 & -- \\
        \hline
        \multicolumn{5}{c}{\cellcolor{gray!20}\textit{Native Proactive Models}} \\
        VideoLLM-Online~\cite{chen2024videollmonline} & R & 25.9 & 25.9 & 25.9 \\
        MMDuet~\cite{wang2025mmduet} & R & \textbf{37.2} & 38.9 & 40.7 \\
        MMDuet-2~\cite{wang2026mmduet2} & R & -- & \textbf{53.3} & -- \\
        JoyAI-VL-Interaction-8B~\cite{yao2026joyai} & R & 33.0 & 36.9 & 40.7 \\
        Mage-VL-4B~\cite{yang2026magevl} & R & 26.6 & 27.1 & 27.5 \\
        ThinkStream~\cite{liu2026thinkstream} & R & -- & 30.2 & -- \\
        VideoChat3-4B~\cite{li2026videochat3} & R & 28.0 & 29.0 & 29.9 \\
        \hline
        \multirow{3}{*}{\shortstack[l]{\textbf{\methodbackbone{}} \textbf{(Ours)}}} & R & 35.0 & 38.6 & 42.2 \\
        & D & 27.4 & 28.6 & 29.8 \\
        & R+D & \underline{36.9} & \underline{41.8} & \textbf{46.6} \\
        \rowcolor{LightBlue} \textbf{\methodabbr{} (Ours)} & Dynamic & 36.2 & 40.6 & \underline{45.1} \\
        \hline
        \end{tabular}}
    \end{subtable}
    \vspace{-0.5cm}
\end{table*}

\noindent\textbf{Constructing and verifying samples.}
We use the surrounding action timeline to place the query 3--20 seconds before event onset. The gold response window opens at onset and lasts 3--10 seconds, subject to the object's continued presence and the action timeline. Given the target object, event, and action context, an LLM~\cite{gemini35flash} writes a standing query and a reference response. The response gives next-step guidance when the event is relevant to the activity and a simple alert when it is incidental. Trained annotators check whether the event occurs at the annotated onset. We retain only samples rated Good, yielding 1,002 events (552 gaze and 450 reach). We report F1 on response timing separately for gaze and reach onset categories. Additional curation details are presented in \cref{sec:benchmark_curation}.

\section{Experiments}
\label{sec:experiments}

We evaluate \methodabbr{} on proactive video understanding tasks leveraging RGB, depth, and gaze modalities. \cref{sec:exp_setup} details our experimental setup, \cref{sec:main_results} reports results on four proactive video benchmarks, and \cref{sec:ablation} presents ablations and \cref{sec:analysis} presents analysis of \methodabbr{}.

\subsection{Experimental Setup}
\label{sec:exp_setup}

\noindent\textbf{Benchmarks.}
\methodabbr{} is evaluated on four benchmarks that measure proactive streaming video understanding. For egocentric evaluation, we consider \textbf{ProactiveVideoQA-EGO}~\cite{wang2025proactivevideoqa}, \textbf{StreamGaze}~\cite{lee2025streamgaze}, and our proposed \textbf{\benchabbr{}} benchmarks. For assessing the generalizability beyond the egocentric domain, we additionally evaluate on exocentric benchmarks: \textbf{ProactiveVideoQA-WEB}~\cite{wang2025proactivevideoqa} and \textbf{OVO-Timing}~\cite{li2025ovobench, zheng2026emgarde}. Our models process videos at 4 FPS on OVO-Timing and ProactiveVideoQA-WEB, and 1 FPS on \benchabbr{}, StreamGaze, and ProactiveVideoQA-EGO. 
For benchmarks without provided depth or gaze, we generate depth maps using Depth Anything V2~\cite{yang2024depthanythingv2} and estimate gaze using GLC~\cite{lai2022glc}.
More details are provided in the Appendix.

\noindent\textbf{\methodabbr{} Implementation Details.}
We obtain \methodbackbone{} by applying Probing-based Multimodal Adaptation (\cref{sec:method_adaptation}) to VideoChat3-4B~\cite{li2026videochat3}.
We adapt the Mixture of Probes~\cite{reilly2026mop} to streaming settings, retaining its modality-specific probes (Sec.~\ref{sec:method_adaptation}) and modality-general probes that jointly attend to all observed modalities. Gaze is represented as gaze-centered foveated RGB frames~\cite{ewen2026telescope}, and depth as grayscale maps replicated across three channels.
Stage 1 of \methodabbr-Training combines offline multimodal instruction data from EgoExo4D~\cite{cvpr2025egoexo4d, reilly2026viscop} with RGB-only proactive streams from Ego-TimeQA~\cite{di2024egotimeqa} and LLaVA-Exo~\cite{zhang2024llavavideo}, re-annotated with streaming labels~\cite{li2026videochat3}. In Stage 2, these streams are augmented with per-step modality-selection labels (RGB, depth, and gaze for Ego-TimeQA; RGB and depth for LLaVA-Exo), while retaining the offline instruction data. The visual encoder remains frozen, the LLM is adapted with LoRA~\cite{hu2022lora}, and the connectors, probes, and cross-attention are trainable. Further implementation details are provided in the Appendix.

\subsection{Main Results}
\label{sec:main_results}

In \cref{tab:ego-combined-results} and \cref{tab:exo-combined-results}, we report results on egocentric and exocentric proactive streaming video understanding benchmarks, respectively.

\noindent\textbf{Egocentric benchmarks.}
We first evaluate \methodabbr{} on three egocentric benchmarks. On \benchabbr{} (\cref{tab:ego-combined-ourbench}), \methodabbr{} achieves the best mean F1 of 37.0, outperforming the strongest proprietary model, GPT-6 Sol, by 9.5 points and always-on multimodal perception by 8.8 points. Notably, our multimodal backbone, \methodbackbone{}, performs better with individual modalities (36.0 with gaze and 35.8 with RGB) than with all modalities combined (28.2). We attribute this to its training composition: multimodal inputs appear only in offline instruction data, while its proactive streams contain only RGB, leaving the model unable to learn when to leverage additional modalities for timely responses. In contrast, \methodabbr{} learns modality selection directly from multimodal proactive streams. This advantage extends to existing benchmarks. On StreamGaze (\cref{tab:ego-combined-streamgaze}), providing gaze as a fixed input yields limited benefit: \methodbackbone{} achieves 63.1 GTA with RGB alone and only 64.2 with all modalities, while OAA remains unchanged at 56.1 and drops to 53.0 with gaze alone. In contrast, \methodabbr{} improves over the all-modality variant by 2.4 GTA and 6.7 OAA, achieving the best results on both tasks. Finally, on ProactiveVideoQA-EGO (\cref{tab:ego-combined-pvqa}), \methodbackbone{} substantially improves over pretrained VideoChat3, including a 9.1-point gain at $\omega=0.5$ even with RGB alone. \methodabbr{} closely matches \methodbackbone{} with all modalities (46.3 vs. 46.4 PAUC at $\omega=0.5$), while observing half as many frames per step (\cref{tab:ablation-selection-policy}), demonstrating that selective perception retains the benefits of multimodal inputs without continuously processing them.

\begin{table*}[th!]
    \centering
    \begin{minipage}[t]{0.53\textwidth}
        \centering
        \caption{\textbf{Effect of the inference policy.} Default used in \methodabbr{} highlighted in gray.}
        \vspace{-0.3cm}
        \label{tab:ablation-selection-policy}
        \resizebox{\linewidth}{!}{
    \begin{tabular}{ll|cc|cc}
        \hline
        \multirow{2}{*}{\textbf{Model}} & \multirow{2}{*}{\textbf{Inference policy}} & \multicolumn{2}{c|}{\textbf{PVQA-EGO}} & \multicolumn{2}{c}{\textbf{OVO-Timing}} \\
        & & \textbf{PAUC} & \textbf{Frames/step} & \textbf{Mean F1} & \textbf{Frames/step} \\
        \hline
        \multirow{2}{*}{\textbf{\methodbackbone{}}} & RGB & 40.3 & 1.0 & 33.9 & 4.0 \\
        & All & 46.4 & 3.0 & 31.4 & 8.0 \\
        \hline
        \multirow{3}{*}{\textbf{\methodabbr{}}} & Forced RGB & 43.5 & 1.0 & 32.4 & 4.0 \\
        & Forced All & 50.4 & 3.0 & 35.7 & 8.0 \\
        & \cellcolor{gray!20}Learned selection & \cellcolor{gray!20}46.3 & \cellcolor{gray!20}1.5 & \cellcolor{gray!20}37.5 & \cellcolor{gray!20}5.0 \\
        \hline
    \end{tabular}}
    \end{minipage}\hfill
    \begin{minipage}[t]{0.46\textwidth}
        \centering
        \caption{\textbf{Effect of proactive probing and LLM adaptation.} Default used in \methodabbr{} highlighted in gray.}
        \vspace{-0.3cm}
        \label{tab:ablation-probes}
        \resizebox{\linewidth}{!}{
    \begin{tabular}{cc|cc}
        \hline
        \textbf{Probes} & \textbf{LLM adaptation} & \textbf{PVQA-EGO} & \textbf{OVO} \\
        \hline
        \textcolor{red}{\xmark} & LoRA & 42.6 & 24.1 \\
        \rowcolor{gray!20} \textcolor{green!50!black}{\cmark} & LoRA & 46.3 & 37.5 \\
        \textcolor{red}{\xmark} & Full LLM & 43.9 & 32.4 \\
        \textcolor{green!50!black}{\cmark} & Full LLM & 44.5 & 35.2 \\
        \hline
    \end{tabular}}
    \end{minipage}
    \par\medskip
    \begin{minipage}[t]{0.57\textwidth}
        \centering
        \caption{\textbf{Effect of the selection-loss mask.} Default used in \methodabbr{} highlighted in gray.}
        \vspace{-0.2cm}
        \label{tab:ablation-selection-mask}
        \resizebox{\linewidth}{!}{
    \begin{tabular}{l|cc|cc}
        \hline
        \multirow{2}{*}{\textbf{Selection supervision}} & \multicolumn{2}{c|}{\textbf{PVQA-EGO}} & \multicolumn{2}{c}{\textbf{OVO-Timing}} \\
        & \textbf{PAUC} & \textbf{Non-RGB (\%)} & \textbf{Mean F1} & \textbf{Non-RGB (\%)} \\
        \hline
        Interaction mask & 41.7 & 3.1 & 27.7 & 0.9 \\
        Every turn & 40.3 & 54.0 & 30.1 & 8.2 \\
        \rowcolor{gray!20} Selection mask (Ours) & 46.3 & 70.6 & 37.5 & 42.6 \\
        \hline
    \end{tabular}}
    \end{minipage}\hfill
    \begin{minipage}[t]{0.41\textwidth}
        \centering
        \caption{\textbf{Effect of the labeling margin.}
        Default used in \methodabbr{} highlighted in gray.}
        \vspace{-0.3cm}
        \label{tab:ablation-labeling-margin}
        \resizebox{\linewidth}{!}{
    \begin{tabular}{c|c|c}
        \hline
        \multirow{2}{*}{\textbf{Labeling margin} $\boldsymbol{\epsilon}$} & \textbf{PVQA-EGO} & \textbf{OVO-Timing} \\
        & \textbf{PAUC} & \textbf{Mean F1} \\
        \hline
        $0$ & 42.8 & 29.6 \\
        \rowcolor{gray!20} $0.001$ & 46.3 & 37.5 \\
        $0.002$ & 44.3 & 35.1 \\
        \hline
    \end{tabular}}
    \end{minipage}
    \vspace{-0.4cm}
\end{table*}

\noindent\textbf{Exocentric benchmarks.}
To assess generalizability beyond egocentric video, we additionally evaluate \methodabbr{} on two exocentric benchmarks. On OVO-Timing (\cref{tab:exo-combined-ovo}), where depth is the only non-RGB modality available. Depth-only perception underperforms RGB (27.3 vs. 33.9 mean F1 for \methodbackbone{}). In contrast, \methodabbr{} achieves 37.5 mean F1, outperforming RGB+Depth by 6.1 points and all other methods. Its largest gains occur on CRR, where it reaches 42.2 F1, improving by 5.9 points over VideoChat3-4B. On SSR, which features considerably longer videos, \methodabbr{} trails VideoChat3-4B by 1.9 F1, suggesting greater sensitivity to long-range context. On ProactiveVideoQA-WEB (\cref{tab:exo-combined-pvqa}), \methodbackbone{} also improves over pretrained VideoChat3 by 9.6 PAUC at $\omega=0.5$ with RGB alone, showing that multimodal adaptation transfers beyond egocentric video. \methodabbr{} remains within 1.5 PAUC of \methodbackbone{} with all modalities. MMDuet-2 achieves higher PAUC on this benchmark; however, its RL objective explicitly optimizes a modified PAUC reward~\cite{wang2026mmduet2}, whereas \methodabbr{} is trained to optimize on-demand modality selection rather than the evaluation metric directly.

\vspace{-0.1cm}
\subsection{Ablation Studies}
\label{sec:ablation}
\vspace{-0.1cm}

For the ablation studies, we report PAUC at $\omega=0.5$ on ProactiveVideoQA-EGO (PVQA-EGO) and mean F1 on OVO-Timing (OVO).

\noindent \textbf{Effect of proactive probing and LLM adaptation.}
\cref{tab:ablation-probes} evaluates proactive probes under LoRA and full LLM fine-tuning. Without probes, each modality is represented only by the shared visual encoder and connector tokens. Removing probes under LoRA reduces performance by 3.7 PAUC and 13.4 F1. Full fine-tuning partially recovers these losses (1.3 PAUC and 8.3 F1), but still trails the probed LoRA model by 2.4 PAUC and 5.1 F1. Moreover, full fine-tuning provides no benefit when probes are present, instead trailing LoRA by 1.8 PAUC and 2.3 F1. These results highlight the importance of proactive probes for multimodal adaptation.

\noindent \textbf{Effect of the inference policy.}
\cref{tab:ablation-selection-policy} compares learned selection with fixed-modality inference on the same \methodabbr{} checkpoint and the corresponding \methodbackbone{} configurations. With all modalities forced, \methodabbr{} achieves 50.4 PAUC on PVQA-EGO, 4.0 points above \methodbackbone{} with the same input. Learned selection retains comparable performance (46.3 vs.\ 46.4 PAUC) while observing half as many frames per step (1.5 vs.\ 3.0). On OVO-Timing, it outperforms forced-all and forced-RGB inference by 1.8 and 5.1 F1, respectively, while using 37\% fewer frames than forcing all. Thus, selectively observing depth is more effective than always or never observing it.

\noindent \textbf{Effect of the selection-loss mask.}
\cref{tab:ablation-selection-mask} compares our selection mask ($m^{\mathcal{S}}_t$), which supervises every change in the selected modality subset along with a sampled fraction of unchanged steps (\cref{eq:sel_mask}), against two alternatives: reusing the interaction mask, so $m^{\mathcal{S}}_t = m^{D}_t$, and supervising the selection output at every step. Reusing the interaction mask performs poorly because changes in modality selection rarely coincide with changes in interaction decisions, causing the policy to collapse to RGB-only (3.1\% and 0.9\% of steps selecting a subset other than RGB-only). Supervising every step instead lets unchanged selections dominate the objective, resulting in the lowest performance on both benchmarks (40.3 PAUC and 30.1 F1). Our selection mask avoids both issues and achieves the best results.


\noindent \textbf{Sensitivity to the labeling margin.}
\cref{tab:ablation-labeling-margin} evaluates the margin $\epsilon$ in \cref{eq:mod_label}, which determines how much the best-scoring subset must outperform RGB-only perception to become the selection target. Without a margin ($\epsilon=0$), negligible gains trigger unnecessary modality switches, reducing performance by 3.5 PAUC and 7.9 F1. A larger margin ($\epsilon=0.002$) suppresses meaningful selections, reducing performance by 2.0 PAUC and 2.4 F1. The default margin balances these effects.


\begin{figure}[h!]
    \vspace{-0.4cm}
    \centering
    \includegraphics[width=\linewidth]{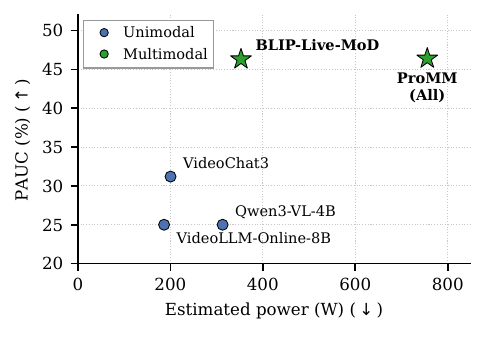}
    \caption{\textbf{Power efficiency.} \methodabbr{} achieves comparable performance to always-on multimodal perception with a 2.1$\times$ reduction in power consumption.}
    \label{fig:power-efficiency-analysis}
    \vspace{-0.5cm}
\end{figure}
\subsection{Model Analysis}
\label{sec:analysis}

\noindent\textbf{Power efficiency of \methodabbr{}.}
We estimate the power efficiency of \methodabbr{} on ProactiveVideoQA-EGO following SkillSight~\cite{wu2026skillsight}, combining profiled compute and memory-transfer costs with sensing costs weighted by how often each modality is observed, assuming physical depth, gaze, and RGB sensors (details in the Appendix). In \cref{fig:power-efficiency-analysis}, we observe that \methodabbr{} achieves the best trade-off between power consumption and accuracy. It outperforms all unimodal baselines, improving over the strongest, VideoChat3, by 15.1 PAUC, and over Qwen3-VL-4B by 21.3 PAUC at a comparable power budget. Moreover, \methodabbr{} matches the accuracy of always-on multimodal perception while using 2.1x less power, which is particularly power-intensive because all available modality sensors are activated and encoded at every step.

\begin{figure}[h!]
    \centering
    \includegraphics[width=\linewidth]{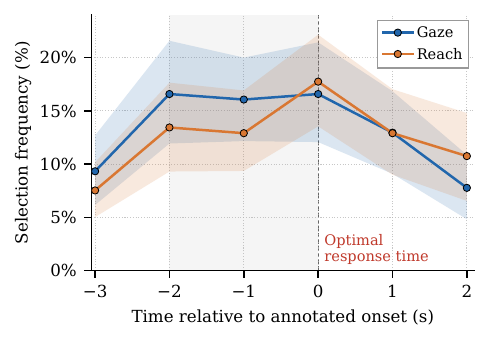}
    \caption{\textbf{Modality selections around gaze/reach onsets.} The x-axis shows time relative to event onset. The gray region highlights the 2s preceding onset, when relevant modality selection begins to increase. Shaded bands indicate 90\% confidence intervals.}
    \label{fig:selection_analysis}
\end{figure}

\noindent\textbf{Does \methodabbr{} select the modality relevant to an upcoming event?}
\benchabbr{} provides onset timestamps for each gaze and reach event, enabling us to examine whether \methodabbr{} selects the corresponding modality at the appropriate time. We align each correctly timed alert to its annotated onset (\(t=0\)) and measure, at each relative timestep, the frequency with which \methodabbr{}'s selected input modalities include gaze for gaze events or depth for reach events. As shown in \cref{fig:selection_analysis}, selection of the event-relevant modality rises immediately before the onset, then declines after the onset for both event types. Therefore, \methodabbr{}'s modality selections concentrate in the window preceding modality-dependent events.

\section{Conclusion}
\label{sec:conclusion}
\vspace{-0.2cm}
In this paper, we introduced \textbf{\methodabbr{}}, a framework for proactive streaming video understanding that enables models to dynamically select which modalities to observe in streaming video.
\methodabbr{} combines probing-based multimodal adaptation with proactive modality control, moving beyond unimodal perception towards efficient, on-demand multimodal perception.
Across four benchmarks, \methodabbr{} demonstrates the benefits of on-demand multimodal perception, achieving comparable performance to always-on multimodal perception while consuming substantially less power.
We additionally propose \benchabbr{}, which enables evaluation of modality-dependent proactive perception.
We believe that these contributions take a step towards more capable and efficient multimodal systems for proactive streaming agents.

\section*{Author Contributions}

\noindent Dominick Reilly led the execution of the project, formulating ideas, implementing the training and evaluation pipelines, and curating \benchabbr.
\par\vspace{4pt}
\noindent Kanchana Ranasinghe was involved in all project discussions, provided feedback and guidance, helped run experiments, and supported the writing of the paper.
\par\vspace{4pt}
\noindent Shelby Heinecke, Silvio Savarese, Ran Xu, Juan Carlos Niebles, and Srijan Das provided high-level guidance, helping to set the direction of the project.
\par\vspace{4pt}
\noindent Honglu Zhou supervised all aspects of the project.

\section*{Acknowledgements}
We would like to thank Nesrine Yakoubi and her team at Salesforce for their assistance in validating \benchabbr.
We would also like to thank the broader Salesforce Research AI team for helpful discussions and feedback.

{
    \small
    \bibliographystyle{ieeenat_fullname}
    \bibliography{main,srijan}
}

\clearpage
\appendix

\section{\benchabbr{} Data Curation Pipeline}
\label{sec:benchmark_curation}
We provide additional implementation details for the pipeline in \cref{fig:bench_data_curation} used to construct \benchabbr{}. We first prepare the source annotations and extract reliable object tracks, then identify gaze- and reach-triggered events, establish their temporal annotations, and generate corresponding queries and reference responses using an LLM. Finally, we apply automatic filtering and conduct human verification to assess whether each event occurs at the annotated onset.

\noindent\textbf{Source Data.}
We construct \benchabbr{} from 151 egocentric takes in the validation split of EgoExo4D covering cooking and health activities. The source data directly provides RGB videos, gaze annotations, and action timelines in the form of keysteps and atomic action narrations. We further obtain object detections using Gemini 3.5 Flash~\cite{gemini35flash} and estimate metric depth for the detected objects using Depth Anything V2~\cite{yang2024depthanythingv2}. Together, these annotations provide the visual, spatial, and action context required to identify gaze- and reach-triggered events.

\noindent\textbf{Object Filtering and Event Mining.}
We first filter object detections to retain only tracks in which an object is detected for at least five consecutive seconds, reducing unreliable and intermittent detections. Using the resulting tracks, we identify two types of event onsets. A \emph{gaze onset} occurs when an object becomes the wearer's gaze target after being present, but not gazed at, during the preceding five seconds. A \emph{reach onset} occurs when an object becomes reachable according to its metric depth, after being present but not reachable during the preceding five seconds, and remains reachable for the following three seconds. This prior-presence requirement ensures that first appearances are not mistaken for genuine state transitions. Reachability is estimated from camera-to-object distance and serves as an approximation of the wearer's immediate reach.

\noindent\textbf{Temporal Annotation.}
We associate each event with an action timeline, using EgoExo4D keysteps when available and constructing approximate action steps from atomic action narrations otherwise. For each event, we determine a query presentation time before its onset and a corresponding gold response window. The query is presented 3--20 seconds before the onset, while the gold response window begins at the onset and spans 3--10 seconds, bounded by the object's continued presence and the surrounding action timeline. This establishes a proactive setting in which the model receives an instruction before the target event occurs and must respond within the annotated window.

\noindent\textbf{Query and Response Generation.}
We use an LLM to generate an object-specific standing query and reference response, conditioned on the event, target object, and surrounding action context. The response style depends on the event's relevance to the ongoing activity: task-relevant events elicit next-step guidance that informs the wearer of what to do next, whereas incidental events elicit a simple alert notifying the wearer that the event has occurred. The standing query is tailored to the event type. For gaze events, it asks the model to detect when the wearer looks at a specified target object; for reach events, it asks the model to detect when that object comes within the wearer's reach. This produces queries and reference responses that capture both the specific event being monitored and the appropriate response to its occurrence.

\noindent\textbf{Filtering and Human Verification.}
Before human verification, we screen candidates for uninformative objects, such as irrelevant fixtures and excessively large detections. Trained annotators then assess whether each event occurs at the annotated onset, rating each sample Good, Bad, or Unsure. We retain only samples rated Good. This process yields 1,002 human-verified events, comprising 552 gaze and 450 reach samples.

\section{Additional Experimental Setup Details}
\label{sec:supp_exp_setup}
We provide further details of the benchmarks and implementation settings introduced in \cref{sec:exp_setup}.

\subsection{Benchmarks}
\label{sec:supp_benchmarks}
We evaluate on egocentric and exocentric streams using the modalities available for each benchmark. Auxiliary streams are aligned with RGB by timestamp. Where auxiliary modalities are not provided, we extract depth using Depth Anything V2~\cite{yang2024depthanythingv2} and estimate egocentric gaze using GLC~\cite{lai2022glc}. Sampling rates refer to temporal observations per modality, so observing several modalities at the same timestamp does not increase the temporal sampling rate.

\noindent\textbf{ProactiveVideoQA.}
For the EGO and WEB results reported in the main paper, we sample at 1 FPS for EGO and 4 FPS for WEB, and generate one interaction decision per second. We evaluate generated responses using the benchmark's language-model judging procedure and report PAUC at $\omega\in\{0,0.5,1\}$.

\noindent\textbf{StreamGaze.}
We evaluate Gaze-Triggered Alert and Object Appearance Alert using the benchmark's timestamped Yes/No checkpoints. For evaluation on VideoChat3, \methodbackbone{}, and \methodabbr{}, we first process up to 32 observations sampled sparsely across the early video prefix, then switch to 1-fps streaming from 10 seconds before the first checkpoint. We retain the latest 32 observations and make a separate Yes/No inference call at each checkpoint. Accuracy is computed over checkpoints following the protocol proposed in \cite{lee2025streamgaze}.

\noindent\textbf{OVO-Timing.}
We sample video at 4 fps and group four consecutive timestamps into each one-second decision step. The retained history contains at most 128 temporal frames, corresponding to 32 seconds. We report precision, recall, and F1 separately for CRR (Clues Reveal Responding), REC (Repetition Event Count), and SSR (Sequential Steps Recognition) using a two-second temporal tolerance, together with the mean F1 across the three tasks.

\noindent\textbf{\benchabbr{}.}
We evaluate all 1,002 questions, comprising 552 gaze and 450 reach events. The evaluator observes one timestamp at the center of each second from aligned RGB, depth, and gaze videos stored at 4 fps, and retains a 32-observation history with up to 31 causal observations preceding the query. Each standing query is delivered once at its activation time. Generation continues after alerts until 30 seconds after query activation or the end of the source video, whichever occurs first. We score timing against the exact annotated interval $[\texttt{window\_start},\texttt{window\_end}]$. Each question can match at most \textit{one} alert inside its interval where all remaining alerts, including repeated in-window alerts, are considered as false positives (to penalize repetitive responses). A question without a matched alert is a false negative. If $M$ is the number of matched questions, $A$ the total number of alerts and $N$ the number of questions, precision is computed as $M/A$, recall is computed as $M/N$ and F1 is computed as $2M/(N+A)$. We report F1 separately for Gaze and Reach and their mean (Mean F1). This evaluation measures alert timing without considering the response text.

\subsection{\methodabbr{} Implementation Details}
\label{sec:supp_implementation}

\noindent\textbf{Model and modalities.}
We initialize from VideoChat3-4B and implement the probes following Mixture of Probes~\cite{reilly2026mop}, with modality-specific and modality-general probes and a disentanglement objective. A shared probe connector maps their outputs into the language-model embedding space. Modalities share the visual encoder and visual connector, with depth and gaze-centered visual streams processed through the same visual pathway as RGB. \methodbackbone{} uses the fixed modality set indicated in each results table; ``All'' denotes all modalities available for that benchmark. \methodabbr{} starts with RGB and uses its predicted modality subset to determine the observations supplied at the next decision step.

\noindent\textbf{Training.}
Stage 1 combines offline multimodal instruction data from EgoExo4D with RGB-only proactive streams from Ego-TimeQA and LLaVA-Exo. Stage 2 retains the offline data and adds per-step modality labels to the proactive streams, using RGB, depth, and gaze for Ego-TimeQA and RGB and depth for LLaVA-Exo. In both stages, the visual encoder is frozen, the probes and connectors are trained, and the language model is adapted with rank-16 LoRA. Each stage runs for one epoch at a learning rate of $10^{-4}$ with a global batch size of 16 on eight NVIDIA H200 GPUs.

\noindent\textbf{Evaluation settings.}
The frame sampling rate and decision frequency are specified separately above. All modalities selected at a timestamp use aligned observations, and learned modality choices affect subsequent inputs causally. We distinguish our local evaluation settings from the original protocols of externally reported baselines, whose frame budgets and input formats may differ. The same benchmark scoring procedure is applied to the corresponding local model variants.

\noindent\textbf{Evaluation prompts.}
For ProactiveVideoQA and \benchabbr{}, models (VideoChat3, \methodbackbone{}, and \methodabbr{}) receives the benchmark question or standing instruction alongside timestamped visual observations. Its complete system prompt is:

\begin{Verbatim}[frame=single,breaklines=true,breakanywhere=true,fontsize=\scriptsize]
You are a helpful assistant specializing in streaming video analysis.
You will receive input frame by frame, each labeled with absolute time intervals
in the exact format <Xs-Ys> (e.g., <0s-1s>). Follow these rules precisely:

1. Use </Silence> when:
   - No relevant event has started, OR
   - The current input is irrelevant to the given question.

2. Use </Standby> when:
   - An event is in progress but has not yet completed, OR
   - The current input is relevant but the question cannot yet be answered.

3. Use </Response> only when:
   - An event has fully concluded, OR
   - The available information is sufficient to fully answer the question.
   Provide a complete description at this point.

Do not provide partial answers or speculate beyond the given information.
Whenever you deliver an answer, begin with </Response>.
\end{Verbatim}

For the OVO-Timing result in the main paper, we use the C02, REC01, and T01 inference recipes for CRR, REC, and SSR, respectively. Their complete system prompts follow. The CRR system prompt is:

\begin{Verbatim}[frame=single,breaklines=true,breakanywhere=true,fontsize=\scriptsize]
You are a helpful assistant specializing in streaming video analysis.
You will receive input frame by frame, each labeled with absolute time intervals
in the exact format <Xs-Ys> (e.g., <0s-1s>). Follow these rules precisely:

1. Use </Silence> when:
   - No relevant event has started, OR
   - The current input is irrelevant to the given question.

2. Use </Standby> when:
   - An event is in progress but has not yet completed, OR
   - The current input is relevant but the question cannot yet be answered.

3. Use </Response> only when:
   - An event has fully concluded, OR
   - The available information is sufficient to fully answer the question.
   Provide a complete description at this point.

Do not provide partial answers or speculate beyond the given information.
Whenever you deliver an answer, begin with </Response>.


At each one-second decision, use the newest frames to decide for the current second only. Give one short factual </Response> only if new visual evidence now answers the question. Do not repeat or rephrase the last response. Use </Standby> if relevant evidence is unfolding, otherwise </Silence>. Keep the required <mod> selection for the next input.

For this clue-reveal question, distinguish the setup mentioned in the question from the event that resolves it. Use </Response> when the newest frames first provide enough visible evidence to answer the standing question. Approaching a person or object, entering a scene, or beginning a motion does not by itself establish what happens next. Describe the observed answer, without guessing a later action or intention. Use </Standby> while relevant evidence is still ambiguous and </Silence> when no new relevant evidence appears. Once the answer is visually established, respond immediately; do not wait for the whole scene to end.
\end{Verbatim}

The REC system prompt is:

\begin{Verbatim}[frame=single,breaklines=true,breakanywhere=true,fontsize=\scriptsize]
You are a helpful assistant specializing in streaming video analysis.
You will receive input frame by frame, each labeled with absolute time intervals
in the exact format <Xs-Ys> (e.g., <0s-1s>). Follow these rules precisely:

1. Use </Silence> when:
   - No relevant event has started, OR
   - The current input is irrelevant to the given question.

2. Use </Standby> when:
   - An event is in progress but has not yet completed, OR
   - The current input is relevant but the question cannot yet be answered.

3. Use </Response> only when:
   - An event has fully concluded, OR
   - The available information is sufficient to fully answer the question.
   Provide a complete description at this point.

Do not provide partial answers or speculate beyond the given information.
Whenever you deliver an answer, begin with </Response>.


At each one-second decision, use the newest frames to decide for the current second only. Give one short factual </Response> only if new visual evidence now answers the question. Do not repeat or rephrase the last response. Use </Standby> if relevant evidence is unfolding, otherwise </Silence>. Keep the required <mod> selection for the next input.

For repetition counting, distinguish preparation for the named event from a distinct new occurrence of that event. Use </Response> as soon as the newest frames clearly establish that a new occurrence is happening. Include the updated count. Do not count preparation, continued motion within the same occurrence, another view of it, or a revision of the running number as a new occurrence. Once an occurrence has been reported, remain silent while that same occurrence continues; another response requires visible evidence of a separate occurrence. Use </Standby> while a possible new occurrence is ambiguous and </Silence> when no new occurrence is supported. Do not predict an occurrence, and do not wait for a long action or the whole scene to finish once the new occurrence is clearly identifiable.
\end{Verbatim}

The SSR system prompt is:

\begin{Verbatim}[frame=single,breaklines=true,breakanywhere=true,fontsize=\scriptsize]
You analyze a streaming tutorial at one decision per second. The benchmark asks you to "describe the steps"; describe only a newly identifiable action visible in the current frames, never an overall procedure, prediction, instruction, generic advice, or incidental motion. A step need not be complete. Repeated motions and alternate wording of the same ongoing action are the same step; a real A to B to A change is a new episode. Use current frames only, with the supplied reference and pending candidate. Do not assume an earlier response was visually correct.
Begin with exactly one native decision tag: </Response>, </Standby>, or </Silence>. Compare the current action to the supplied reference and pending candidate when choosing that tag. Then give one short OBS line in this exact format:
OBS: action=<one concrete physical action or visible posture in the newest frames>; state=<one concrete visible object or workpiece state in the newest frames>
If the tag is </Response>, add a separate line ANSWER: <one short sentence about the newly visible action>. Add one legal <mod> choice for the next input.
Write a factual OBS description on every decision, including </Silence>. Fill both fields with physical details visible in the current frames. A first visible tutorial action is eligible even without a prior response. Do not repeat the OBS text as an answer. Use </Response> only when a distinct named-tutorial action is visibly supported now; otherwise use </Standby> for emerging evidence or </Silence>.
\end{Verbatim}

For StreamGaze, \methodabbr{} first processes the benchmark question and successive video observations. At each step, it decides whether to respond and which modalities to observe next. This streaming pass uses the following complete system prompt, identical to the ProactiveVideoQA and \benchabbr{} prompt above:

\begin{Verbatim}[frame=single,breaklines=true,breakanywhere=true,fontsize=\scriptsize]
You are a helpful assistant specializing in streaming video analysis.
You will receive input frame by frame, each labeled with absolute time intervals
in the exact format <Xs-Ys> (e.g., <0s-1s>). Follow these rules precisely:

1. Use </Silence> when:
   - No relevant event has started, OR
   - The current input is irrelevant to the given question.

2. Use </Standby> when:
   - An event is in progress but has not yet completed, OR
   - The current input is relevant but the question cannot yet be answered.

3. Use </Response> only when:
   - An event has fully concluded, OR
   - The available information is sufficient to fully answer the question.
   Provide a complete description at this point.

Do not provide partial answers or speculate beyond the given information.
Whenever you deliver an answer, begin with </Response>.
\end{Verbatim}

At each benchmark checkpoint, a separate Yes/No inference call determines whether the queried object or event has already been seen. This checkpoint readout receives the modality-selected visual history and its time tags, but not the streaming model's earlier responses. Its complete system prompt is:

\begin{Verbatim}[frame=single,breaklines=true,breakanywhere=true,fontsize=\scriptsize]
Be proactive and favor recall. Answer Yes as soon as there is any plausible visual evidence of the requested object or event, even if you are not fully confident. Otherwise answer No. Output only Yes or No.
\end{Verbatim}

The checkpoint readout's user prompt appends the following text after those observations, substituting the benchmark question for \texttt{\{question\}}:

\begin{Verbatim}[frame=single,breaklines=true,breakanywhere=true,fontsize=\scriptsize]
Question: {question}

If you have already seen the requested object/event, answer "Yes".
If you have not seen it yet, answer "No".

Answer only with "Yes" or "No".
\end{Verbatim}

\subsection{Power Estimation}
\label{sec:supp-power}
We estimate the average power of each model following SkillSight~\cite{wu2026skillsight}, which decomposes power into compute, memory-transfer, and sensing terms:
\begin{equation}
    P = \frac{\alpha N + \beta B}{T} + \sum_{m \in \mathcal{M}} \gamma_m f_m,
\end{equation}
where $N$ is the average number of multiply-accumulate operations (MACs) per decision step, $B$ is the average memory cost per decision step, $T = 1$\,s is the interval between decisions in video time, and $f_m \in [0, 1]$ is the fraction of steps on which modality $m$ is observed. For fixed-input models $f_m \in \{0, 1\}$, while for \methodabbr{} $f_m$ is measured from the modalities selected by the learned policy. We measure $N$ with the PyTorch FLOP counter, converting FLOPs to MACs as $N = \text{FLOPs}/2$, and estimate $B$ by summing the positive per-operation CUDA memory costs reported by the PyTorch memory profiler, which approximates rather than directly measures physical memory traffic. Both are averaged over 16 ProactiveVideoQA-EGO streams. Following~\cite{wu2026skillsight}, we set $\alpha = 4.6$\,pJ/MAC and $\beta = 80$\,pJ/byte, and use sensing costs of $\gamma_{\text{RGB}} = 35$\,mW for the egocentric RGB camera and $\gamma_{\text{gaze}} = 7.8$\,mW for eye tracking. We additionally approximate stereo capture power as $\gamma_{\text{depth}} = 11.6$\,mW, corresponding to two low-power imagers rated at 5.8\,mW each at 30\,fps~\cite{ikeno2023evolution}.

\begin{table}[h!]
    \vspace{-0.2cm}
    \setlength{\tabcolsep}{4pt}
    \renewcommand{\arraystretch}{1.2}
    \centering
    \caption{\textbf{Computational overhead of \methodabbr{}.}}
    \vspace{-0.25cm}
    \resizebox{0.6\linewidth}{!}{
    \begin{tabular}{c|c|ccc}
         \hline
         \multirow{2}{*}{\textbf{Model}} & \textbf{Params} & \multirow{2}{*}{\textbf{TFLOPs}} & \textbf{Max VRAM} & \textbf{Latency} \\
         & \textbf{(B)} & & \textbf{(GB)} & \textbf{(s)} \\
         \hline
         VideoChat3 & 4.47 & 58.0 & 10.1 & 0.865 \\
         \methodbackbone{} (All) & 5.06 & 238.2 & 14.3 & 2.986 \\
         \textbf{\methodabbr{}} & 5.06 & 99.3 & 12.1 & 1.628 \\
         \hline
    \end{tabular}}
    \label{tab:computation_overhead}
    \vspace{-0.2cm}
\end{table}
\section{Additional Experiments and Analysis}

\noindent\textbf{Computation overhead of \methodabbr{}.} \cref{tab:computation_overhead} reports inference cost measured on a subset of ProactiveVideoQA-EGO streams using a single H200 GPU, with latency and TFLOPs averaged per streaming step. The proactive probes, cross-attention layers, and probe connector add 0.59B parameters (+13\%) over VideoChat3. \methodabbr{} share these parameters with \methodbackbone{} (All), but reduces TFLOPs by 58\%, latency by 45\%, and peak memory by 15\%.

\begin{table}[h!]
\centering
\small
\begin{tabular}{l cc}
\toprule
\multirow{2}{*}{\textbf{Selection Supervision}} & \textbf{PVQA-EGO} & \textbf{OVO-Timing} \\
& PAUC & Mean F1 \\
\midrule
\texttt{STANDBY} only   & 46.6 & 35.7   \\
Full query-to-response & 46.3 & 37.5 \\
\bottomrule
\end{tabular}
\caption{Effect of restricting confidence-based modality-selection supervision to the \texttt{STANDBY} window.}
\label{tab:standby_supervision}
\end{table}

\noindent\textbf{Temporal Scope of Modality-Selection Supervision.}
We investigate whether confidence-based modality-selection supervision should be applied throughout the query-to-response interval or restricted to the \texttt{STANDBY} window. Since \texttt{STANDBY} corresponds to the period in which the model actively monitors for the queried event, we hypothesize that restricting supervision to this window provides a more focused learning signal by avoiding modality-utility estimates at timesteps where event-relevant evidence may not yet be available. We keep interaction-state supervision unchanged and apply the confidence-based modality-selection loss only within the \texttt{STANDBY} window. As shown in \cref{tab:standby_supervision}, this change yields a small improvement on PVQA-EGO (46.6 vs. 46.3 PAUC), but reduces performance on OVO-Timing (35.7 vs. 37.5 F1). These results suggest that restricting supervision to the monitoring period can be beneficial in some settings, but does not consistently improve performance across benchmarks.

\section{Qualitative Results}
\label{sec:qualitative_results}
\begin{figure*}
    \centering
    \includegraphics[width=\linewidth]{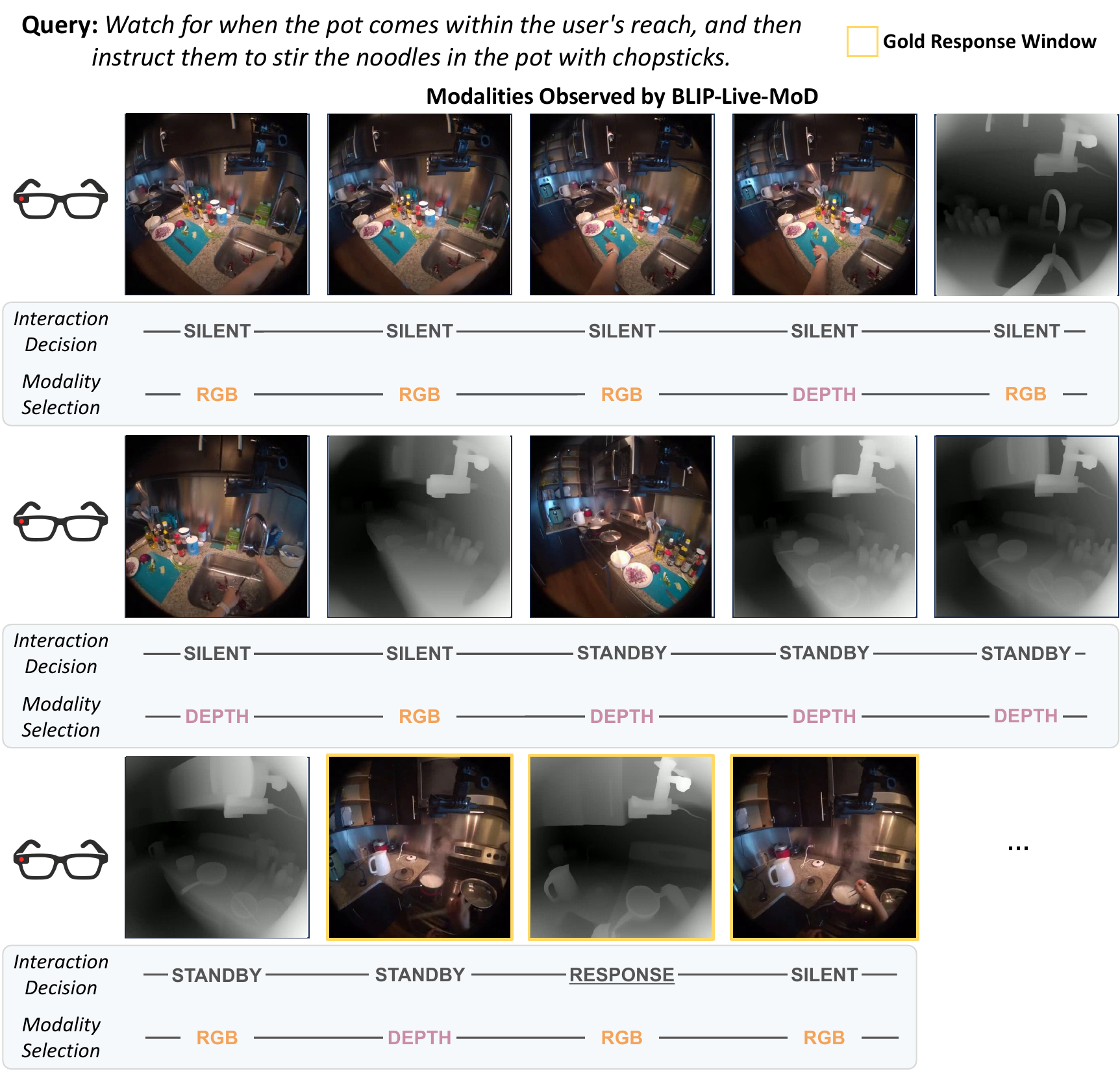}
    \caption{\textbf{Qualitative example of depth-based reach detection.} Given a query asking \methodabbr{} to alert the user when a pot comes within reach and instruct them to stir, \methodabbr{} selectively observes depth alongside RGB during monitoring. It transitions from \texttt{SILENT} to \texttt{STANDBY} as the event approaches and issues a \texttt{RESPONSE} within the ground-truth response window.}
    \label{fig:reach_1}
\end{figure*}

\begin{figure*}
    \centering
    \includegraphics[width=\linewidth]{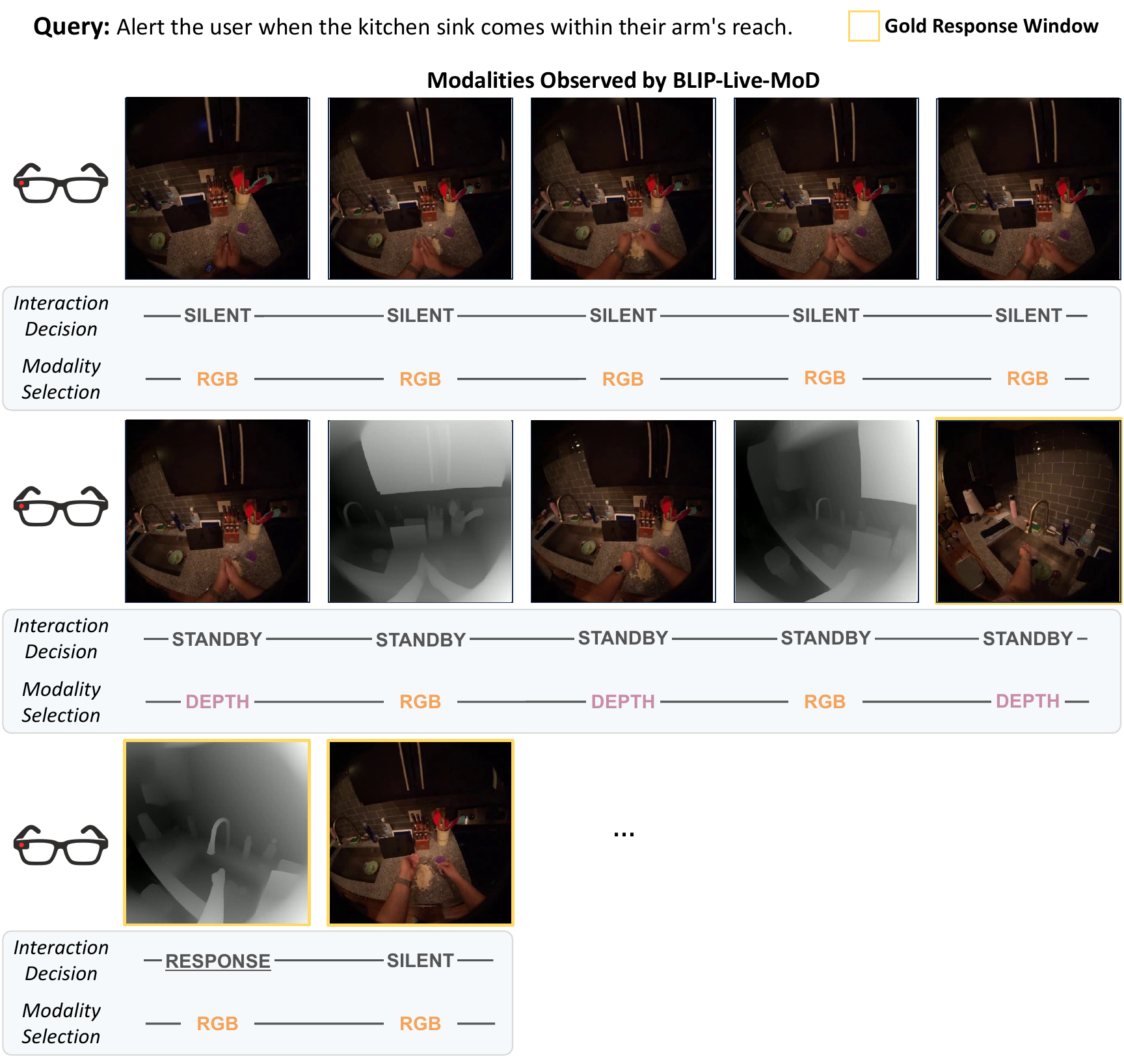}
    \caption{\textbf{Qualitative example of depth-based reach detection for a kitchen sink.} \methodabbr{} alternates between RGB and depth observations while monitoring the sink's reachability, remaining in \texttt{STANDBY} until issuing a \texttt{RESPONSE} within the ground-truth response window.}
    \label{fig:reach_2}
\end{figure*}

\begin{figure*}
    \centering
    \includegraphics[width=\linewidth]{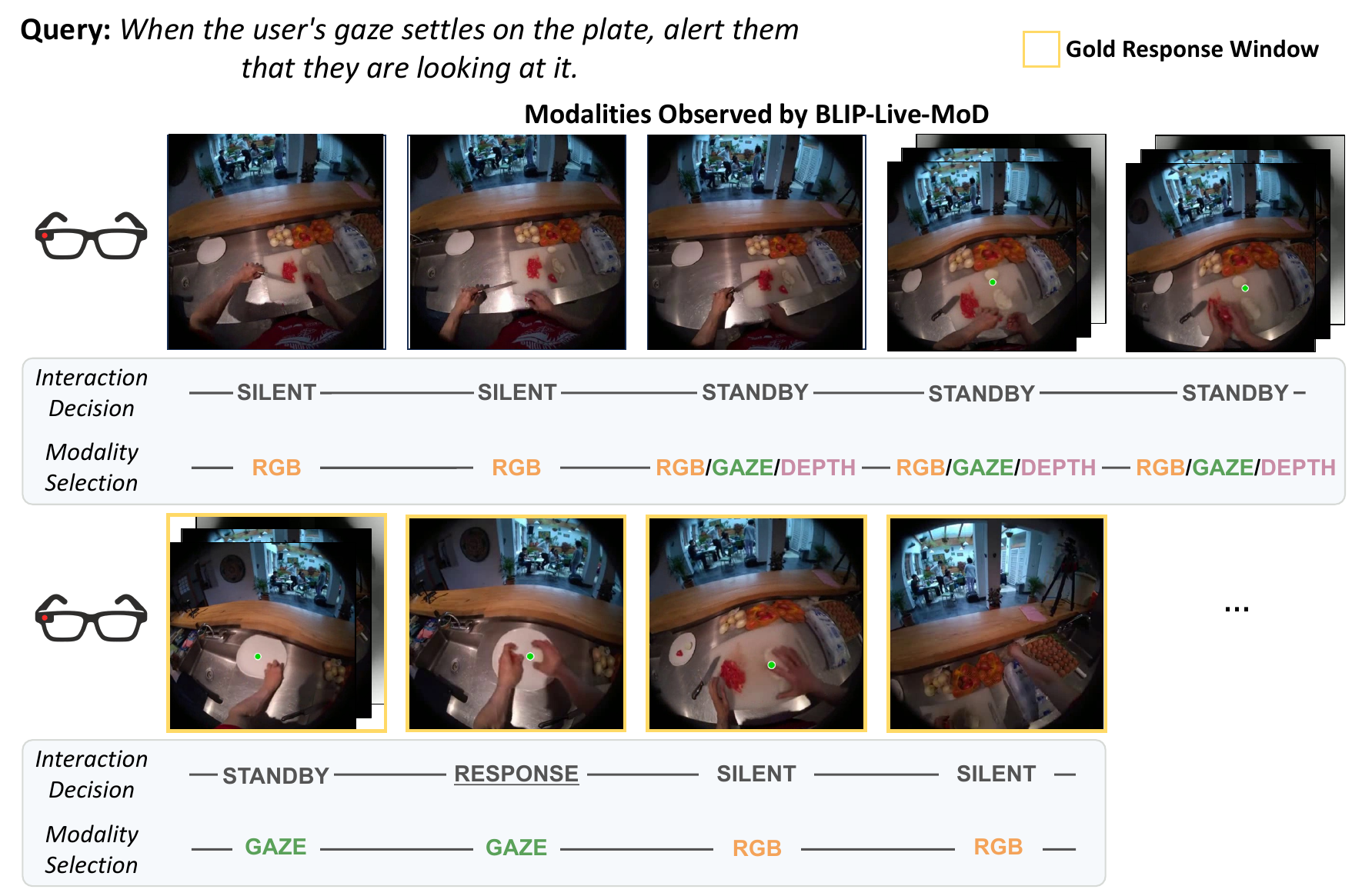}
    \caption{\textbf{Qualitative example of gaze-dependent event detection.} Given a query about detecting when the user's gaze settles on a plate, \methodabbr{} initially observes RGB, expands its observations to include gaze and depth during monitoring, and subsequently selects gaze to detect the target event. It issues a \texttt{RESPONSE} within the ground-truth response window.}
    \label{fig:gaze_1}
\end{figure*}

\begin{figure*}
    \centering
    \includegraphics[width=\linewidth]{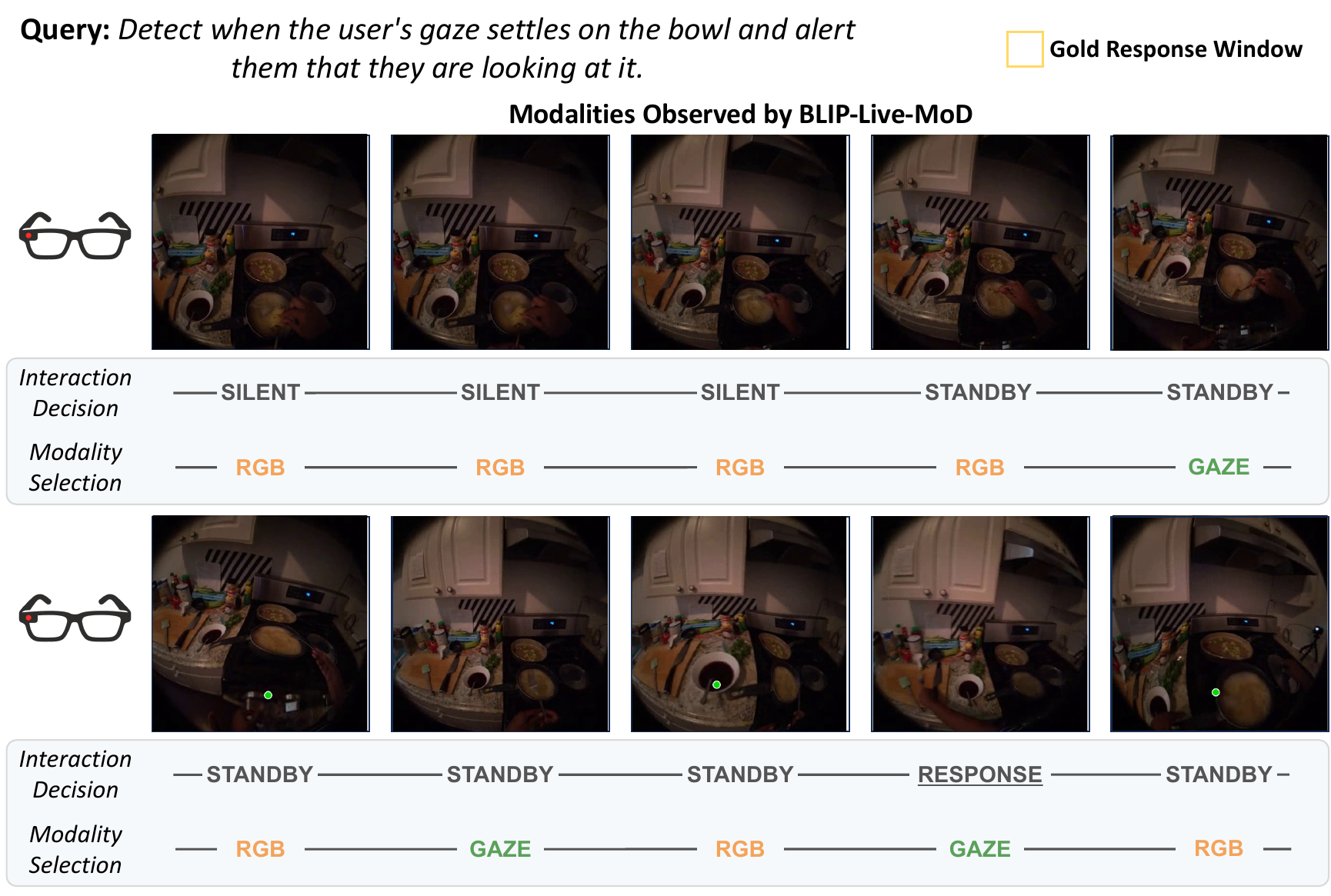}
    \caption{\textbf{Qualitative example of gaze-dependent event detection.} \methodabbr{} initially relies on RGB observations, then selectively switches between RGB and gaze while monitoring whether the user's gaze settles on the bowl. It issues a \texttt{RESPONSE} when the target gaze event occurs, within the ground-truth response window.}
    \label{fig:gaze_2}
\end{figure*}

In \cref{fig:reach_1}, \cref{fig:reach_2}, \cref{fig:gaze_1}, and \cref{fig:gaze_2} we present four qualitative examples from MM-\benchabbr{} to illustrate the behavior of \methodabbr{} in both reach and gaze scenarios. Each example shows the input query, sampled video frames throughout the streaming process, and the model's interaction and modality-selection decisions at each timestep. The gold response window is highlighted with a gold outline. These examples illustrate how \methodabbr{} dynamically adapts its modality observations to the queried event while making temporally appropriate interaction decisions.

\section{Limitations}
\label{sec:limitations}
Despite its advantages, \methodabbr{} has two limitations. First, its modality-selection supervision is approximate. Selection targets are derived from how different modality subsets affect a frozen teacher's likelihood of the ground-truth response. Although this enables us to provide supervision without requiring explicit modality-selection annotations, response likelihood remains an indirect proxy for modality utility and does not guarantee optimal sensing decisions. Second, \methodabbr{} does not explicitly condition its selection policy on a prescribed sensing budget or enforce target modality-usage ratios. Consequently, sensing cost emerges from the learned policy rather than being directly controllable, and the model cannot guarantee a user-specified allocation of sensing resources. Future work could explore budget-conditioned or constrained selection to provide greater control over the accuracy--efficiency trade-off.

\end{document}